%% file: main_arxiv.tex
\RequirePackage[T1]{fontenc}
\documentclass[10pt,letterpaper,conference]{IEEEtran}
\usepackage[letterpaper,margin=1in]{geometry}
\usepackage{times}
\usepackage{graphicx,xcolor,booktabs,amsmath,amssymb}
\usepackage[numbers]{natbib}
\PassOptionsToPackage{hyphens}{url}
\usepackage[bookmarks=true,bookmarksnumbered=true,hidelinks]{hyperref}
\input{sections/arxiv/frontmatter_en}
\input{authors_arxiv}
\hypersetup{pdftitle={\PaperTitle},pdfauthor={\PreprintAuthors},
  pdfsubject={Underwater robotics and stereo-inertial localization}}
\newcommand{\CamsTrainingLocation}{Appendix~\ref{app:cams-training}}

\begin{document}
\pagestyle{plain}
\twocolumn[%
  \centering
  {\fontsize{22}{26}\selectfont\PaperTitle\par}
  \vspace{11pt}
  {\large\PreprintAuthors\par}
  \vspace{3pt}
  {\normalsize\PreprintAffiliations\par}
  \vspace{2pt}
  {\small\textsuperscript{*}Corresponding author, \ContactEmail\par}
  \vspace{6pt}
]
\suppressfloats[t]
\PaperAbstract
\input{sections/arxiv/figure_discussion_en}

\section*{Code and Data Availability}
We provide TAL source components, trained RAISE and CAMS
policies, and code and processed data for the ring experiments
at \ProjectURL. The release excludes raw recordings
and device configurations.

\section*{Acknowledgments}
This work received financial support from Dixia Fan's group at
Westlake University's \LabName{}.

\appendices
\section{Training and Model Selection for RAISE and CAMS}
\label{app:cams-training}
\input{sections/arxiv/cams_training}

\section{Fixed Windows and Adaptive Motion Selection}
\label{app:fixed-windows}
\input{sections/arxiv/motion_selection}

\section{Towing Platform Kinematics and Reference Trajectories}
\label{app:reference}
\input{sections/arxiv/reference_trajectory}

\section{Motion Compensation and Joint Estimation}
\label{app:derivations}
\input{sections/arxiv/motion_derivations}

\clearpage
\phantomsection
\addcontentsline{toc}{section}{References}
\bibliographystyle{plainnat}
\bibliography{references}
\end{document}

%% file: sections/arxiv/frontmatter_en.tex
\newcommand{\PaperTitle}{Self-Localization and Relative Obstacle Pose Estimation During Underwater Supermaneuvers}
\newcommand{\PaperAbstract}{%
\begin{abstract}
During underwater supermaneuvers, rapid turns can carry mapped
landmarks out of view as similar obstacles overlap.
An identity switch can then mimic camera motion. Our stereo-inertial system estimates the robot's pose in the map
and the body-relative poses of unmarked rings of unknown size and location.
Turn-Aware Localization (TAL) predicts
gaps in feature coverage, refines the camera projection model online,
and uses visual--inertial tilt at exposure to constrain map alignment
when landmarks reappear. We train two recurrent policies by
reinforcement learning. In Ring Association and Invariance-based
Size Estimation (RAISE), the first policy assigns stereo observations to rings
or defers ambiguous matches. Self-supervised regression
uses each ring's constant diameter to correct view-dependent fitting bias.
Consistency-Aware Motion Sharing (CAMS) jointly
estimates camera motion from stationary rings over two time windows.
Between stereo fits, the second policy selects a motion estimate
using observation quality and inter-ring consistency.
Across 113 underwater towing trials, TAL reduced median position
root-mean-square error from 9.17\,cm with initially aligned OpenVINS to 6.04\,cm.
RAISE correctly resolved all 792 decisions with known identities
(691 matches and 101 waits). On 50 separately evaluated sequences,
RAISE reduced mean absolute opening-diameter error from 1.972\,cm
with contour fitting to 0.648\,cm. In dual-ring replay, CAMS reduced
the 99th percentile of ring-center error by 44.1\% relative to
independent compensation. Compared with holding the last stereo fit,
full compensation reduced the 95th percentile by 76.1\%.
\end{abstract}
}

%% file: authors_arxiv.tex
\newcommand*{\ContactEmail}{\href{mailto:fandixia@westlake.edu.cn}{\texttt{fandixia@westlake.edu.cn}}}
\newcommand*{\ProjectURL}{\url{https://github.com/williammhu/underwater-supermaneuvers}}
\newcommand*{\AuthorMark}[1]{\texorpdfstring{\textsuperscript{#1}}{}}
\newcommand*{\PreprintAuthors}{Chuanjing Hu\AuthorMark{1,2}, Hang Xu\AuthorMark{1}, Likang Song\AuthorMark{1}, Song Xia\AuthorMark{1}, and Dixia Fan\AuthorMark{1,*}}
\newcommand*{\PreprintAffiliations}{\textsuperscript{1}Westlake University, Hangzhou, China\qquad
  \textsuperscript{2}Carnegie Mellon University, Pittsburgh, PA, USA}
\newcommand*{\LabName}{\mbox{i\textsuperscript{4}--FSI Lab}}

%% file: sections/arxiv/figure_discussion_en.tex
\section{Introduction}
\label{sec:introduction}
\begin{figure}[t]
\centering
\includegraphics[width=\columnwidth]{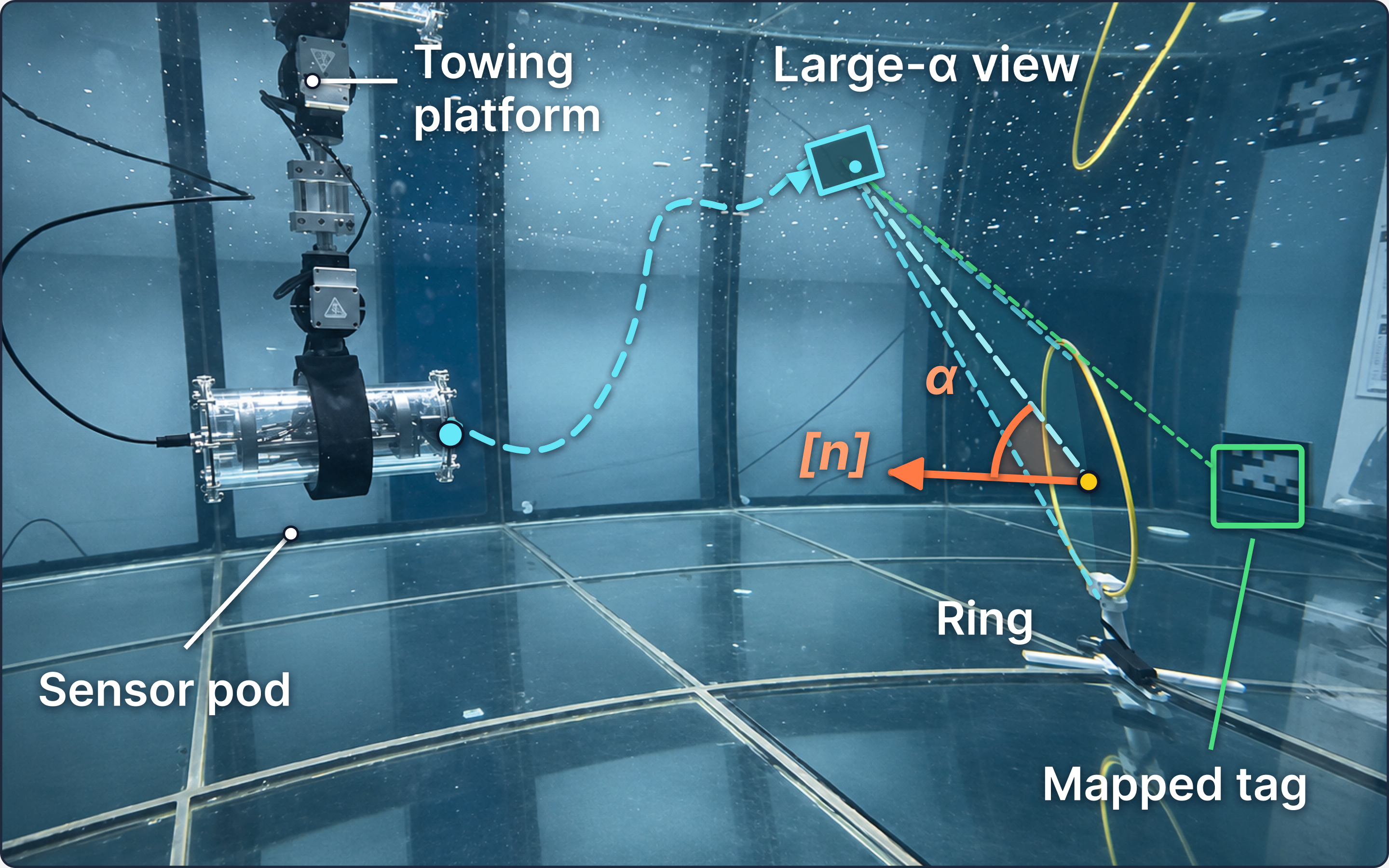}
\caption{The wall tag anchors the sensor pod in the map. The curved
dashed arrow traces the pod's trajectory during the supermaneuver. For the unit
bearing $\hat{\mathbf r}$ from the left camera center to the ring center,
either unit normal $\mathbf n\in[\mathbf n]$ gives the same viewing angle
$\alpha=\arccos|\hat{\mathbf r}^{\top}\mathbf n|\in[0^\circ,90^\circ]$.}
\label{fig:teaser}
\end{figure}

An underwater robot approaching a subsea service panel~\citep{palomeras2016intervention}
must find a route past obstacles~\citep{manderson2020nav2goal}. On a slow,
single-axis approach, one calibrated camera can track a visible obstacle's bearing.
A frontal target of known size also supplies metric range~\citep{hartley2004multiple}.
In our five-axis towing trials, \emph{underwater supermaneuvers} combine
translation with rapid changes in yaw and pitch. At the fastest setting,
the sensor pod traveled at 1.52 body lengths per second. A turn can carry the wall tag
in Fig.~\ref{fig:teaser} out of view and change an obstacle's bearing before
its stereo estimate arrives. The robot needs its map position to stay on
course and each obstacle's current body-relative pose to judge where it can turn.

Agile aerial robots benefit from external motion
capture~\citep{lupashin2014arena} and onboard LiDAR--inertial
odometry~\citep{xu2022fastlio}. Underwater, radio attenuation limits wireless
feedback~\citep{lloret2012underwater}, turbidity restricts laser
range~\citep{heffner2025uli}, and refraction through camera housings alters
image formation~\citep{treibitz2012flat}. These constraints motivate our use
of onboard stereo vision and inertial sensing for both localization tasks.

When the last wall tag leaves view, the robot relies on natural features
to track its motion. During a sharp turn, a grid cell can still be full
of features about to leave the image. Our \emph{Turn-Aware Localization
(TAL)} predicts gaps in the next image and selects features in the
current image that will project into them.
Surviving tracks refine the camera projection model during motion.
When landmarks reappear on a single wall, an error in camera tilt can shift
the position fitted to their corners. TAL fixes the visual--inertial tilt
at exposure to recover map position and heading.

Unlike the mapped wall tags, obstacles may be repositioned between
operations. We consider unmarked tubular rings whose dimensions and map
poses are unknown. During a rapid turn, two similar rings may overlap
in the image and reappear in a different order. If one ring disappears,
even an accurate stereo fit to the other can be assigned to the wrong
track. The separation between the rings then appears as camera
displacement. Our \emph{Ring Association and Invariance-based Size
Estimation (RAISE)} uses a recurrent reinforcement learning policy to
jointly assign stereo observations to individual rings, allowing either
track to wait for a clearer view. Maintaining each ring's identity also
provides a constraint on its geometry. Although oblique views can
produce different diameter estimates from nearly identical visible
arcs, the physical opening remains constant. We exploit this invariance
to learn a view-dependent correction without ground-truth diameter labels.

While one track waits for a new observation, the robot continues to
turn and translate. Even a correctly associated stereo fit describes
the ring at exposure. By the time the fit becomes available, the ring's
relative pose may already have changed. For rings that remain stationary
over a short interval, their centers occupy different positions but
undergo the same camera transformation. An observation of one ring can
therefore help update the relative position of another. The difficulty
is deciding which motion estimate to trust. A partially occluded ring
can yield a biased translation estimate, while a longer observation
history can retain errors from earlier views. Our \emph{Consistency-Aware
Motion Sharing (CAMS)} jointly estimates camera motion over multiple
time horizons. A second recurrent reinforcement learning policy uses
observation history and inter-ring geometric consistency to select
among individual and joint motion estimates for updating ring centers
between stereo fits.

Our work makes four contributions. To maintain self-localization through
rapid turns, TAL anticipates gaps in feature coverage, refines the camera
projection model online, and fixes camera tilt at exposure when landmarks
reappear. During the same turn, RAISE uses reinforcement learning to
decide whether to assign a stereo observation to a ring or wait for
a clearer view. Within each track, the ring's constant diameter provides
a self-supervised signal for correcting view-dependent fitting bias.
To update relative poses between stereo fits, CAMS exploits the common motion observed by stationary
rings to jointly estimate camera translation over multiple time horizons.
A reinforcement learning policy selects the motion source using observation
history and geometric consistency. Finally, we integrate both localization
tasks into a stereo-inertial system and evaluate accuracy, observation
availability, and processing performance through five-axis underwater
towing experiments and recorded-data replay.

\raggedbottom
\section{Related Work}
\label{sec:related-work}

\subsection{Underwater Localization and Agile Maneuvering}
Vision-based localization has enabled agile underwater robots to maneuver
in confined environments. \citet{duecker2020hydrobatics} integrated onboard
visual localization into the guidance and control of a micro underwater
robot. \citet{bauschmann2023apriltag} examined how camera calibration,
observation distance, and highly dynamic motion affect underwater AprilTag
localization. When mapped landmarks leave the field of view,
visual--inertial odometry can track local motion~\citep{geneva2020openvins}.
Subsequent landmark observations can anchor the trajectory to a global
map~\citep{lynen2015localization}. How much drift accumulates between
these observations depends in part on which features survive the turn.

\citet{carlone2016anticipation} predicted the utility of feature sets
for visual--inertial navigation along a future trajectory. TAL predicts
which image regions will lack features in the next frame and uses
that forecast to guide feature extraction in the current frame.
With a fixed feature budget, a candidate that will fill a predicted
gap takes priority even if its current region already has many tracks.

Gravity can reduce the degrees of freedom in absolute pose
estimation~\citep{sweeney2015gravity}. \citet{shen2026gevi} used
gravity to constrain underwater visual--inertial tracking. TAL uses
the tilt estimated during the turn to constrain map alignment when
tags reappear on a single wall. Fixing tilt at exposure leaves only
position and heading to estimate from stereo tag corners.

\subsection{Ring Geometry and Multi-Object Association}
\citet{xu2024stereo} used four light beacons on a docking ring
for stereo localization. For unmarked rings, the visible contours
supply the geometric constraints.
\citet{soheilian2014circle} studied multi-view reconstruction of circular
targets and the uncertainty of the recovered geometry.
\citet{liu2019circle} recovered the pose and unknown radius of a circular
target from binocular observations. For a tubular ring, the opening
diameter depends on both the centerline radius and the tube radius.
At oblique viewing angles, short visible arcs can admit several plausible
combinations of these parameters. \citet{bian2019scale} used geometric
consistency across views to supervise depth and ego-motion estimation.
RAISE exploits a related constraint at the object level. Stereo provides
metric scale, while variations in the estimated opening diameter of the
same ring provide a training signal for correcting view-dependent fitting bias.

Learning this correction requires tracking the same ring across views.
\citet{xiang2015track} modeled each track as a Markov decision process
and learned to associate detections over time. \citet{aharon2022botsort}
compensated for camera motion before associating tracks and detections.
In stereo, choosing a match also uses one detection in each image.
Two plausible stereo pairs can share a left detection but differ on
the right. Accepting either pair rules out the other for both tracks.
RAISE therefore selects stereo pairs and assigns them to tracks in
one decision. Each detection can be used at most once, and either
track can wait.

\begin{figure*}[!t]
\centering
\includegraphics[width=\textwidth]{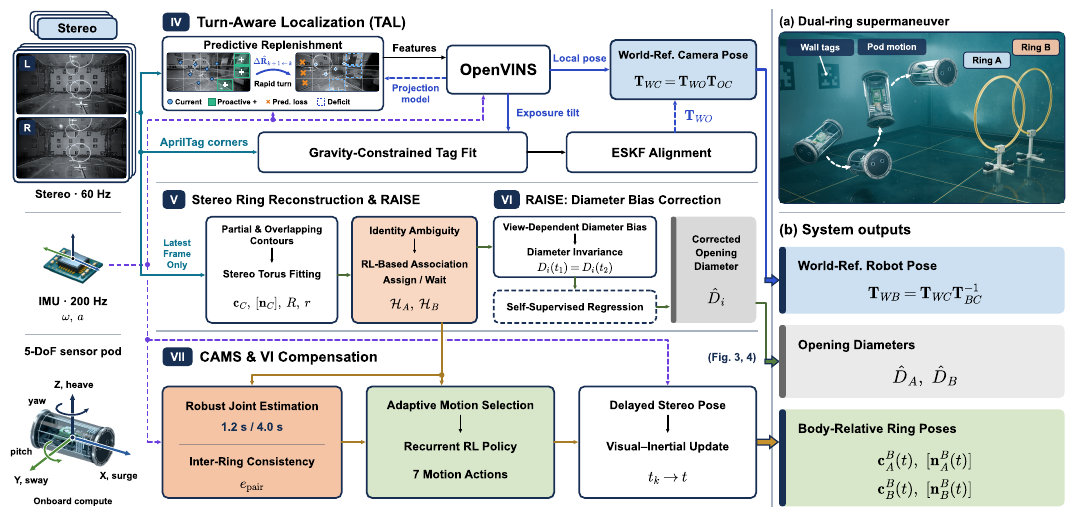}
\caption{Stereo-inertial localization during a dual-ring turn.
(a) The robot moves past two unmarked rings and mapped wall tags.
(b) TAL converts the camera pose in the map to the robot pose
using the fixed camera-to-body transform. RAISE maintains separate
measurement histories for the two rings and corrects each opening diameter.
CAMS selects the motion source for updating the ring centers between
stereo fits. Gyroscope measurements update the plane normals.}
\label{fig:overview}
\end{figure*}

\subsection{Motion Compensation and Cooperative Estimation}
\citet{li2020streaming} evaluated perception at each instant using
the latest available output. \citet{delama2026delay} jointly estimated
navigation states and unknown measurement delays. In our setting,
the stereo exposure time is known. The difficulty is that the robot
can turn and translate before the fit arrives. The task is to propagate
the measured ring pose using camera motion since exposure and deliver
the updated body-relative pose by the receiver's query deadline.

In underwater semantic simultaneous localization and mapping,
\citet{singh2024optiacoustic} used
probabilistic data association and opti-acoustic measurements to
jointly estimate vehicle trajectories and object locations. CAMS
estimates the motion needed to update a ring center without building
a global map of the rings. Over a short interval, stationary rings
have distinct centers but constrain the same camera translation.
After rotation compensation, a change in the vector between centers
reveals disagreement without identifying which estimate is biased.
CAMS uses this residual, observation quality, and recent history to
decide whether to share one ring's motion, use a joint fit over either
window, compensate independently, or apply rotation alone.

\section{Problem Formulation and System Overview}
\label{sec:problem-overview}
The robot in Fig.~\ref{fig:overview}(a) uses a stereo camera and an
inertial measurement unit (IMU) to estimate its pose in the map and
the pose of each ring relative to its body. The map gives the poses
of wall-mounted AprilTags~\citep{olson2011tags}. The poses and
dimensions of the unmarked rings are unknown. The rings may move
between operations, but we assume they remain stationary over each
motion estimation window.

Let $W$, $B$, and $C$ denote the map, body, and left-camera frames.
$T_{AB}$ maps coordinates from $B$ to $A$. At query time $t_q$, we seek
the robot pose $T_{WB}$ and each ring's body-relative center
$\mathbf c_i^B$, unoriented normal
$[\mathbf n_i^B]=\{\mathbf n_i^B,-\mathbf n_i^B\}$, and opening diameter $D_i$.
For a stereo exposure at $t_k$ and an update at $t_k\leq t\leq t_q$,
\begin{equation}
\begin{aligned}
\mathbf c_i^C(t)&=R_{t\leftarrow k}\mathbf c_i^C(t_k)+\mathbf t_{t\leftarrow k},\\
{[\mathbf n_i^C(t)]}&=[R_{t\leftarrow k}\mathbf n_i^C(t_k)],\\
D_i(t)&=D_i(t_k).
\end{aligned}
\label{eq:shared-motion}
\end{equation}
Here $R_{t\leftarrow k}$ rotates vectors into the current camera axes.
The translation $\mathbf t_{t\leftarrow k}$ is the negative of the
optical-center displacement expressed in those axes.

Each ring retains its own diameter across views. We use this
constraint to correct view-dependent fitting bias within each track.
Over a common time interval, all stationary rings undergo the same
camera-frame transformation. A joint fit therefore estimates a
separate center for each ring and a shared motion for updating those
centers between stereo fits. We transform the updated geometry into
the body frame using $T_{BC}$ (Fig.~\ref{fig:overview}(b)). At $t_q$,
the receiver uses only estimates already delivered.

\section{Turn-Aware Localization (TAL)}
\label{sec:estimation}
\label{sec:turn_selfloc}
The robot can travel a substantial distance between losing sight of
one wall tag and detecting the next. Its position in the map then
depends on how well local odometry tracks the turn and how accurately
the robot recovers map alignment when tags return. TAL addresses these
two stages by predicting which features will remain visible and using
the tilt estimated during the turn to constrain the next map update.

\subsection{Predictive Feature Replenishment}
While tags are out of view, visual--inertial odometry relies on natural
features. Poor visibility can limit visual tracking
underwater~\citep{rahman2022svin2}. In weakly textured scenes,
rapid pitch and yaw can quickly carry the few available features
out of view.

A grid cell can still meet its feature quota when most of its tracks
are about to leave the image. If we wait until the next exposure to
replenish that cell, the new features cannot constrain motion across
the intervening frame interval. Motion prediction already guides the
search for existing features~\citep{qin2019vinsfusion}. TAL uses the
predicted distribution in the next image to decide where to extract
new features in the current one.

For each eye $e$, we extrapolate the latest gyro rotation and project
current viewing rays into the next image~\citep{hartley2004multiple},
\begin{equation}
\widehat{\mathbf u}_{i,k+1}=
\pi_e\!\left(\widehat{\Delta R}_{e,k+1}
\pi_e^{-1}(\mathbf u_{i,k})\right).
\label{eq:feature_forecast}
\end{equation}
Within the same feature budget, we give priority to candidates that
project into empty cells of a $6\times4$ grid. These features can
establish tracks across the turn before the old tracks disappear.

We replenish when the current count falls below 65\% of the target.
A trusted forecast also triggers replenishment if the predicted count
falls below this threshold or the projected tracks occupy fewer than
six cells. Translation and sudden changes in turn rate can invalidate
the rotation forecast. We suspend predictive guidance when the smoothed
median discrepancy between predicted and tracked positions exceeds 6 pixels.
ORB matching~\citep{rublee2011orb} and geometric verification allow
returning features to start new tracks.

Projection errors during rotation can mimic translation.
OpenVINS~\citep{geneva2020openvins} uses natural features to estimate
local motion and refine the camera projection model online. It updates
the effective focal lengths, principal points, and residual distortion.
The observability of these parameters depends
on motion excitation~\citep{yang2023selfcal}.

\subsection{Gravity-Constrained Map Alignment}
Even with continuous feature tracks, local odometry can drift while
the tags are out of view. When the camera pitches back toward a wall,
the first visible tag corners may all lie on that wall. A change in
camera height can then partially offset a tilt error in the projected
corners. Correcting tilt after fitting can leave a biased position.

Visual--inertial odometry already tracks tilt relative to gravity
during the turn. TAL fixes this tilt at the exposure time $t_k$,
using the orientation $R_{OC}(t_k)$ in the gravity-aligned odometry
frame $O$. We optimize only the camera position $\mathbf p$ and heading
correction $\gamma$~\citep{sweeney2015gravity},
\begin{equation}
\begin{aligned}
R_{WC}&=R_z(\gamma)R_{OC}(t_k),\\
\mathbf x_j^C&=R_{WC}^{\top}(\mathbf X_j^W-\mathbf p),\\
(\hat{\mathbf p},\hat\gamma)
&=\arg\min_{\mathbf p,\gamma}\sum_{e,j}\rho\!\left(
\|\mathbf u_{ej}-\Pi_e^{\rm fix}(\mathbf x_j^C)\|^2\right).
\end{aligned}
\label{eq:tag_geometry}
\end{equation}
For map corner $\mathbf X_j^W$ observed at pixel $\mathbf u_{ej}$,
$\Pi_e^{\rm fix}$ uses the fixed underwater stereo calibration.
Fixing tilt before fitting prevents the optimizer from trading tilt
against height. An error-state Kalman filter~\citep{sola2017eskf} updates the alignment
$T_{WO}$, which remains fixed between tag updates. The body pose is
$T_{WB}=T_{WO}T_{OC}T_{BC}^{-1}$.

We estimate optical-center velocity and acceleration by fusing
odometry with gravity- and lever-arm-corrected IMU measurements
using per-axis weights fixed on development trials.

\section{Stereo Geometry and Multi-Ring Association}
\label{sec:ring-association}
TAL estimates the robot pose $T_{WB}$ in the map. Recovering a ring's
body-relative pose from $T_{WB}$ would also require its current map
pose, which is unknown. We therefore estimate the ring center $\mathbf
c_i^C$, plane normal $[\mathbf n_i^C]$, and opening diameter $D_i$
directly from stereo contours.

Two decisions determine which observations enter each ring's measurement
history. We first establish whether a pair of contours admits a unique
three-dimensional pose. We then determine which ring the reconstructed
geometry belongs to, allowing either track to defer an ambiguous update.

\subsection{Stereo Reconstruction of Tubular Rings}
At oblique angles the projected opening narrows. Tube thickness
also changes the geometry of stereo reconstruction. A planar circle
projects from a single spatial curve~\citep{safaeerad1992circular},
whereas the two cameras see different points of tangency on a tube.
Triangulating corresponding silhouette pixels can therefore pair
rays that touch different surface points.

We instead fit a common torus to the two silhouettes using a
model-to-image objective~\citep{lowe1991fitting}. We extract inner and
outer arcs from YOLO11n-seg masks~\citep{jocher2024yolo11} and use the
mask gradient relative to the ellipse normal to reject artificial end caps.

At tangency, a viewing ray $\ell_j$ passes one tube radius $r$ from
the centerline circle $\Gamma(\mathbf c,[\mathbf n],R)$. For
$\boldsymbol\eta=(\mathbf c,[\mathbf n],R,r)$ we minimize a soft-$L_1$
loss~\citep{barron2019robust} over rays from both cameras in the left-camera frame,
\begin{equation}
\begin{aligned}
e_j(\boldsymbol\eta)&=\frac{f_j}{\lambda_j}
\bigl(\operatorname{dist}(\ell_j,\Gamma)-r\bigr),\\
\widehat{\boldsymbol\eta}&=\arg\min_{\boldsymbol\eta}
\sum_j\rho_{\rm soft}\!\left(e_j(\boldsymbol\eta)^2\right).
\end{aligned}
\label{eq:ring_contour}
\end{equation}
Focal length $f_j$ and closest-approach depth $\lambda_j$ convert
the residual to approximate pixel units. Both views constrain the same center,
normal, and radii without pointwise contour matches. The stereo baseline
sets the metric scale~\citep{hartley2004multiple},
giving $D^{\rm raw}=2(R-r)$. We fit the contours from multiple initial poses and discard
nonfinite solutions and those that violate positive depth.
We merge equivalent solutions among fits with nearly equal residuals.
A pair enters $\mathcal C_k$ only if one distinct pose remains and
the best fit passes checks on convergence, conditioning, residuals,
arc coverage, and inner--outer edge ordering.

\begin{figure}[!t]
\centering
\includegraphics[width=\columnwidth]{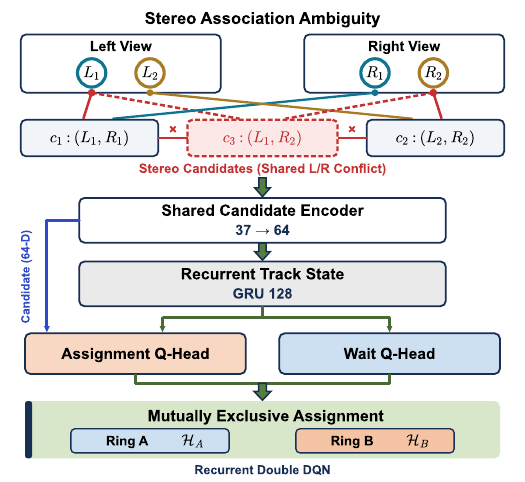}
\caption{Stereo association in RAISE. Candidate $c_3$ shares $L_1$
with $c_1$ and $R_2$ with $c_2$. Both heads use the recurrent track
context. The assignment head also uses the encoding of each
candidate. Only accepted matches update the ring histories.}
\label{fig:raise-association}
\end{figure}

\subsection{Reinforcement Learning for Multi-Ring Association}
A unique pose for a stereo pair does not establish the identity of the
reconstructed ring. In Fig.~\ref{fig:raise-association}, candidate $c_3$
shares its left detection with $c_1$ and its right detection with $c_2$.
Accepting $c_3$ therefore excludes both alternatives. Selecting a match
for one ring changes the assignments available to the other.

A match changes the history used to judge subsequent candidates.
If only ring B remains visible and its fit enters track A, the
next observation of B can agree with the wrong track. The same
error mixes diameter measurements and introduces the separation
between rings into the estimated camera displacement. Waiting
preserves the previous measurement but increases its age.
RAISE learns the discounted return of each match or wait action
under these competing effects.

Once each ring has an initial identity, we retain up to three detections per eye.
A shared encoder processes geometric and image-motion features for
up to nine candidate pairs. A gated recurrent unit
(GRU)~\citep{cho2014gru} maintains each track's history. Given the
joint observations and recurrent context $s_k$, the policy selects
\begin{equation}
(a_A^*,a_B^*)=\arg\max_{(a_A,a_B)\in\mathcal A_k}
\sum_{i\in\{A,B\}}Q_\theta^i(s_k,a_i),
\label{eq:ring-assignment}
\end{equation}
where $\mathcal A_k\subseteq(\mathcal C_k\cup\{\varnothing\})^2$
excludes reuse of a detection in either eye. Either track may wait
($\varnothing$) without refreshing its last measurement.

We train the recurrent policy using double Q-learning with a deep
Q-network (Double DQN)~\citep{vanhasselt2016double}.
For labeled observations, correct and incorrect assignments earn
$+1$ and $-3$. Waiting earns $-0.5$ when a correct pair is available
and zero otherwise. The reward penalizes a wrong match more
heavily than a missed update. We scale rewards by elapsed time in units of 0.2\,s and discount
by 0.95 per unit. Only accepted pairs enter the measurement history
$\mathcal H_i$.

\section{Temporal Estimation of Ring Geometry}
\label{sec:ring-propagation}
Each accepted association adds a stereo measurement to the history
$\mathcal H_i$ of a physical ring. Equation~\eqref{eq:shared-motion}
gives two ways to exploit this history. Across viewpoints, the opening
diameter remains constant, so systematic variations in its fitted value
provide a self-supervised signal for correcting geometric bias. Over the
same interval, the center of a stationary ring changes in camera
coordinates. Once rotation is accounted for, successive center
observations constrain camera translation without requiring the ring's
map position.

\subsection{Self-Supervised Diameter Correction}
At an oblique view, the projected inner and outer contours approach
each other. Small boundary errors can then change the estimated
diameter even when the pose solution is unique. With no known opening
diameter, a single fit gives little indication of the size of this bias.

A single maneuver can expose the same ring to a range of depths,
image positions, and viewing angles. Its constant diameter supplies
a self-supervised signal for learning how the bias varies across these
conditions. We describe each observation by
$\mathbf x=(z,\rho^2,\sin^2\alpha,\sin^4\alpha)^\top$, where $z$ is
optical-axis depth, $\rho$ is the distance of the left detection-box
center from the principal point in normalized image coordinates, and
$\alpha$ is the viewing angle in Fig.~\ref{fig:teaser}.

For training, we group observations by recording and ring identity.
Normalizing each track $i$ removes its unknown diameter. With
$\Delta\mathbf x_{i,k}=\mathbf x_{i,k}-\operatorname{med}_j\mathbf x_{i,j}$
using componentwise medians, we fit a shared model,
\begin{equation}
\begin{aligned}
y_{i,k}&=\log\frac{D_{i,k}^{\rm raw}}
{\operatorname{med}_jD_{i,j}^{\rm raw}},\\
\boldsymbol\beta^*&=\arg\min_{\boldsymbol\beta}
\sum_{i,k}\rho_{\rm soft}\!\left(
(y_{i,k}-\boldsymbol\beta^\top\Delta\mathbf x_{i,k})^2\right).
\end{aligned}
\label{eq:diameter-bias}
\end{equation}
Rescaling all diameters in a track by the same positive factor
leaves~\eqref{eq:diameter-bias} unchanged. We can therefore learn
how bias varies with viewpoint without diameter labels or
assuming that all rings have the same size. A constant scale bias remains
unidentifiable.

At inference, stereo supplies the metric diameter. We apply the
zero-intercept correction
$\widetilde D=D^{\rm raw}\exp(-{\boldsymbol\beta^*}^{\top}\mathbf x)$
using the current, uncentered features. The correction
factor equals one at the feature origin (Appendix~\ref{app:cams-training}).
To suppress transient fitting errors, we take the median of reliable
corrected measurements over the past 2\,s. With insufficient history
we use the current correction alone.
We retain the raw fit outside $0.4\leq z\leq2.5$\,m, for
$\rho^2>0.9$, or for $|{\boldsymbol\beta^*}^{\top}\mathbf x|>0.10$.
The correction leaves the center and normal unchanged.

\subsection{Visual--Inertial Motion Compensation}
A stereo fit describes the ring at exposure $t_k$. At the
receiver query $t_q$, odometry may still lack the endpoint pose
needed to compute motion over $[t_k,t_q]$. We propagate the fit
to the latest state time $t\leq t_q$ supported by the inertial
measurements available to the update.

Integrating gyroscope measurements gives the intervening
rotation~\citep{sola2017eskf}. We recover translation from the same ring
history $\mathcal H_i$ used for diameter correction. After expressing
successive center observations in common axes and accounting for the
camera--IMU lever arm, we subtract them to eliminate the unknown ring
position. We combine the resulting velocity estimate with incoming
inertial measurements to propagate the ring center between stereo fits.

Let $S_s$ rotate IMU axes at time $s$ into common local axes,
$R_{IC}$ rotate camera axes into IMU axes, and $\boldsymbol\ell$
point from the IMU origin to the left optical center in IMU axes.
For $\delta_{jk}=t_k-t_j\in[0.10,1]$\,s within one continuous IMU segment,
\begin{equation}
\begin{aligned}
\mathbf y_{i,k}&=S_{t_k}(R_{IC}\hat{\mathbf c}_{i,k}+\boldsymbol\ell),\\
\bar{\mathbf v}_{i,jk}&=(\mathbf y_{i,j}-\mathbf y_{i,k})/\delta_{jk},\\
\hat{\mathbf v}_{i,k}&=\Pi_{v_{\max}}\operatorname{med}_j\!
\left[\bar{\mathbf v}_{i,jk}+
\int_{t_j}^{t_k}\frac{s-t_j}{\delta_{jk}}\mathbf a_s\,ds\right].
\end{aligned}
\label{eq:ring_velocity}
\end{equation}
The weighted integral of gravity-corrected acceleration $\mathbf a_s$
advances the average IMU-origin velocity to $t_k$. The componentwise
median limits the influence of individual fits. Let $R_s=S_sR_{IC}$,
$\Delta t=t-t_k$, and $R_{t\leftarrow k}=R_t^\top R_{t_k}$. The
translation in~\eqref{eq:shared-motion} follows from
\begin{equation}
\begin{aligned}
\mathbf u_i&=\Delta t\,\hat{\mathbf v}_{i,k}+
\int_{t_k}^{t}(t-s)\mathbf a_s\,ds,\\
\hat{\mathbf t}_{t\leftarrow k}^{(i)}
&=-R_t^\top\!\left[
\Pi_{v_{\max}\Delta t}(\mathbf u_i)
+(S_t-S_{t_k})\boldsymbol\ell\right].
\end{aligned}
\label{eq:ring_readout}
\end{equation}
The last term accounts for lever-arm rotation. $\Pi_b$ projects onto
a ball of radius $b$, with $v_{\max}=1$\,m/s. We assume constant
velocity until a gravity estimate is available. If velocity is
unavailable, we omit IMU-origin translation.

With~\eqref{eq:ring_readout} in~\eqref{eq:shared-motion}, each new
inertial update can advance the center and normal without waiting for
another stereo fit. Using each ring's own translation estimate gives
our independent compensation baseline.

\section{Consistency-Aware Motion Sharing}
\label{sec:cams}
\subsection{Shared Motion and Geometric Consistency}
Independent compensation estimates camera translation separately from
each ring history $\mathcal H_i$. During a turn, one ring may remain
fully visible while the other presents only a short arc. An error in the
latter's fitted center can bias its velocity estimate
in~\eqref{eq:ring_velocity} and lead to a growing position error before
the next stereo update. Meanwhile, the other ring may continue to
provide reliable observations of the same camera motion.

Over any common interval, all stationary rings undergo the same camera
transformation, regardless of their individual positions, orientations,
or diameters. Their independently estimated translations should
therefore agree. We exploit this constraint in two ways. The relative
geometry between rings provides a consistency check, and their combined
observation histories constrain a common motion estimate.

For successive joint observations at $t_j$ and $t_k$, subtracting the
two center equations in~\eqref{eq:shared-motion} gives
\begin{equation}
\begin{aligned}
\mathbf d_k&=\mathbf c_{A,k}-\mathbf c_{B,k}
=R_{k\leftarrow j}\mathbf d_j,\\
e_{\rm pair}&=\|\hat{\mathbf d}_k-
\widehat R_{k\leftarrow j}\hat{\mathbf d}_j\|_2 .
\end{aligned}
\label{eq:pair-consistency}
\end{equation}
Subtraction eliminates camera translation. The remaining relation
depends only on the observed center difference and the inertial
rotation, so the consistency test requires no prior measurement of ring
separation. A large residual indicates disagreement with the
shared-motion model but cannot identify its source. To estimate
translation, we jointly fit the observation histories while allowing
each ring to retain its own unknown position.

\subsection{Multi-Scale Robust Motion Estimation}
We fit the shared motion over two time horizons to capture changes in
observation quality during a turn.

Let $\mathcal H_T$ contain the accepted stereo observations in the
$T$ seconds up to exposure $t_k$, with $\tau_j=t_j-t_k$. We form
$\mathbf z_{i,j}$ by adding the acceleration integral
in~\eqref{eq:ring_velocity}, multiplied by $\delta_{jk}$, to the
rotation-compensated observation $\mathbf y_{i,j}$. We use the gravity
estimate at $t_k$ throughout the window and set
$\mathbf z_{i,k}=\mathbf y_{i,k}$. For each $T$ we solve
\begin{equation}
\begin{aligned}
\boldsymbol\Theta_T^\star
&=\arg\min_{\boldsymbol\Theta}
\Bigg\{\sum_{(i,j)\in\mathcal H_T}
\rho_\sigma\!\left(\|\mathbf r_{i,j}\|_2^2\right)\\
&\hspace{2.6em}+\lambda_g\|\delta\mathbf g\|_2^2
+\lambda_v\|\mathbf v_k\|_2^2\Bigg\},\\
\mathbf r_{i,j}
&=\mathbf z_{i,j}-\mathbf b_i+\tau_j\mathbf v_k
-\tfrac12\tau_j^2\delta\mathbf g .
\end{aligned}
\label{eq:joint-motion}
\end{equation}
The parameters $\boldsymbol\Theta$ comprise a separate intercept
$\mathbf b_i$ per ring, a common IMU-origin velocity $\mathbf v_k$,
and an acceleration correction $\delta\mathbf g$. The Cauchy
loss~\citep{barron2019robust}
$\rho_\sigma(s)=\sigma^2\log(1+s/\sigma^2)$ downweights outlying
center fits.

When CAMS selects a joint fit, each eligible ring starts from
its own fitted center in camera coordinates,
\[
\hat{\mathbf c}_{i,k}^{\,\rm joint}
=R_{t_k}^\top(\mathbf b_i-S_{t_k}\boldsymbol\ell).
\]
We propagate these centers using~\eqref{eq:ring_readout} with
the shared $\mathbf v_k$ and corrected acceleration
$\mathbf a_s-\delta\mathbf g$.

For each window (1.2 or 4.0\,s), we perform six reweighted
least-squares iterations~\citep{zhang1997estimation} with $\sigma=0.025$\,m, $\lambda_g=0.01$,
and $\lambda_v=10^{-5}$. Each fit requires at least three distinct
observation times spanning at least 0.4\,s within one continuous IMU
segment, including the current exposure. The fit can use observations
from just one ring if the other has no measurements in the window.
Appendix~\ref{app:derivations} derives the velocity correction
and the joint least-squares system.

\begin{figure}[!t]
\centering
\includegraphics[width=\columnwidth]{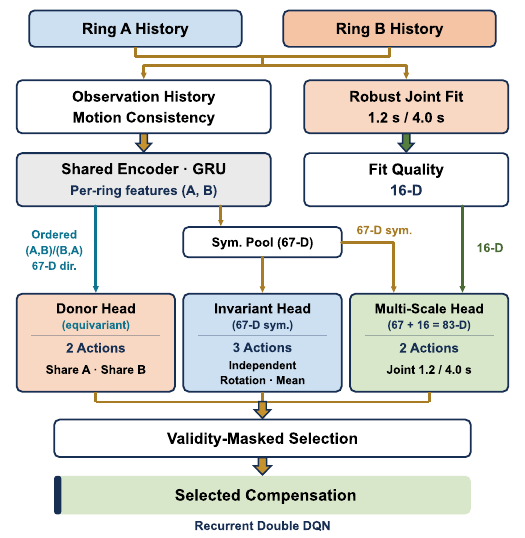}
\caption{Motion selection in CAMS. The donor head scores both
ring orders. Swapping A and B exchanges these two scores and leaves
the other five unchanged. The multi-scale head combines 67 symmetric
features with eight fit-quality features per window to score the two
joint estimates.}
\label{fig:cams-selection}
\end{figure}

\subsection{Reinforcement Learning for Adaptive Motion Selection}
\label{sec:cams-policy}
A short window may contain few reliable observations during an
occlusion. A long window may retain bias from earlier views.
If only one ring remains clearly visible, its own motion estimate
may be more accurate than either joint fit.

Suppose only ring B receives a new fit. If CAMS selects independent
compensation, ring A keeps its previous motion source. A velocity
error that has little effect at the first query can then displace
A's predicted center at later queries. With RAISE assignments
fixed, CAMS learns action values that include these future
rewards (Fig.~\ref{fig:cams-selection}).

A shared GRU encodes fit quality, prediction errors, velocity
dispersion, and inter-ring consistency. The policy also receives
the age and availability of the previous prediction and its
displacement from independent compensation. Window features
describe fit availability, observation count, mean robust weight,
residual statistics, velocity disagreement, and the magnitude
of the acceleration correction.

The policy scores seven actions. It can compensate independently,
rotate only, share either ring's translation, average the two synchronized
translations, or use the joint estimate over 1.2 or 4.0\,s. Swapping
ring labels exchanges the two directional scores and leaves the other
five unchanged. CAMS selects the highest-valued admissible action.

When only one ring receives a new fit, we exclude rotation alone to
avoid discarding the waiting ring's translation estimate. Direct transfer
from the observed ring requires a valid velocity and a joint observation
at the waiting ring's last measurement. We rotate the stored center
difference using~\eqref{eq:pair-consistency} to recover the waiting
center relative to the observed one. Neither this prediction nor a
joint fit resets the measurement timestamp, extends the 1\,s validity
limit, or adds predicted centers to $\mathcal H_i$.

We train CAMS offline with recurrent Double DQN~\citep{vanhasselt2016double}.
At decision $k$, we replay every admissible action on the same
valid ring--query pairs $\mathcal Q_k$. For pair $q$, let
$e_q^0$ and $e_q$ denote the center errors in meters under
independent compensation and the candidate action. For
$|\mathcal Q_k|=0$ all actions receive zero immediate reward.
Otherwise, we use the risk-sensitive loss
$\mathcal L(e)=e+\alpha[e-\delta]_+$, where $[x]_+=\max(x,0)$.
The reward is
\begin{equation}
r_k=\frac{1}{s_r|\mathcal Q_k|}
\sum_{q\in\mathcal Q_k}
\Big[
\mathcal L(e_q^0)-\mathcal L(e_q)
-\beta[e_q-e_q^0-\epsilon]_+
\Big].
\label{eq:cams-reward}
\end{equation}
We set $\alpha=2$, $\delta=0.15$\,m, $\beta=0.4$,
$\epsilon=0.01$\,m, and $s_r=0.10$\,m. The last term penalizes
degradation exceeding 1\,cm on either ring before averaging the gains.
We give more weight to decisions with a larger spread in action rewards
and double the weight for high disagreement or a single-ring update.
We discount future rewards by 0.95 per 0.2\,s. At inference the policy
uses only onboard observations and its recurrent state.

\input{sections/arxiv/experiments_en}

\section{Conclusions and Limitations}
During a rapid turn, a well-populated image region can lose most of
its tracks by the next exposure. Anticipating these losses lets TAL
establish new tracks while the old ones are still visible. Once wall
tags return, the tilt estimated during the turn helps constrain
height. Across 113 underwater towing trials, median 3D position
RMSE fell from 9.17\,cm with initially aligned OpenVINS to
6.04\,cm with TAL.

Tracking the same ring across views turns variation in its fitted
diameter into a training signal for correcting geometric bias. RAISE made no
incorrect assignments in the 792 scored decisions. In a separate
evaluation, correcting this bias before temporal aggregation
reduced mean absolute opening-diameter error from 1.972\,cm
with contour fitting to 0.648\,cm without diameter labels.

When one ring disappears, observations of another stationary ring
can still help update the missing ring's position. The useful length of
the observation history depends on the available evidence. Of the two
fixed windows, 4.0\,s yielded lower P95 ring-center error under high
disagreement, whereas 1.2\,s yielded lower P95 for the waiting ring.
Across all valid queries, CAMS reduced P99 by 44.1\% relative to
independent compensation. We evaluated the seven-action policy
in offline replay and measured onboard latency separately.

Motion sharing assumes that the rings remain stationary within
the estimation window. Independent motion of one obstacle could
bias updates to another. Both rings had the same dimensions, so
generalization of the diameter correction to other sizes remains
untested.

%% file: sections/arxiv/experiments_en.tex
\section{Experiments}
\label{sec:experiments}

\subsection{Experimental Setup and Evaluation Protocol}
\label{sec:experimental-setup}
The five-axis towing platform in Fig.~\ref{fig:teaser} independently
controls translation along three axes, yaw, and pitch. We used it to
reproduce coupled translation and rotation underwater at three speeds.
A ZED X Mini recorded synchronized grayscale stereo images at 60\,Hz
($960\!\times\!600$ pixels per eye) and inertial measurements at
200\,Hz. An NVIDIA Jetson Orin NX processed the data onboard.

At the fast setting, the sensor pod traveled at 1.52 body lengths
per second during simultaneous translation, yaw, and pitch. One body
length corresponds to 0.35\,m. Over the full trajectories, the
translational speed was 0.52\,m/s, and the absolute yaw and pitch
rates were $35.1^\circ$/s and $32.0^\circ$/s, respectively. For each
motion metric, we report the median of the per-trial 95th percentiles.

\emph{Datasets and obstacle configurations.}
The 113 underwater trials for self-localization included 7 slow,
8 medium, and 98 fast maneuvers. The 100 dual-ring sequences for
relative obstacle localization contained 69,665 synchronized stereo
image pairs.

Before the trials, we affixed waterproof rulers underwater and used
the scale markings to position two unmarked tubular rings precisely
at their designated locations. We varied their relative positions
and orientations across five configurations. Each ring had an
opening diameter of 56\,cm and an outer diameter of 60\,cm.
The estimator had no prior knowledge of
these dimensions or the rings' poses in the map. During maneuvers,
the rings overlapped in the images and repeatedly left and reentered
the field of view. At oblique viewing angles, occlusion sometimes
left only part of a ring visible.

\emph{Reference trajectories.}
Encoder feedback from the five-axis towing platform provides the
ground truth for platform motion. For each trial, we transformed
the platform trajectory into the camera reference trajectory using
the calibrated mounting geometry, accounting for the offset of the
optical center from the rotation axes. Appendix~\ref{app:reference}
describes the kinematics, time synchronization, and scoring.

Let $R_{WC}(t)$ and $\mathbf p_{WC}(t)$
denote the reference orientation and position of the camera in
the map frame. At evaluation time $t$, the fixed reference center
and normal of ring $i$ expressed in the camera frame are
\begin{equation}
\begin{aligned}
\mathbf c_{i,\mathrm{ref}}^C(t)
&=R_{WC}^{\top}(t)
\bigl(\mathbf c_{i,\mathrm{ref}}^W-\mathbf p_{WC}(t)\bigr),\\
\mathbf n_{i,\mathrm{ref}}^C(t)
&=R_{WC}^{\top}(t)\mathbf n_{i,\mathrm{ref}}^W .
\end{aligned}
\label{eq:ring-reference}
\end{equation}

\emph{Evaluation metrics.}
For each trial, we computed the root-mean-square error (RMSE) of
3D position and heading over the intervals in which all three
localization methods produced valid estimates. We report the median
RMSE across trials. Association metrics include precision, recall,
F1, and counts of incorrect assignments and missed updates. Only
decisions with known reference identities contribute to these metrics.
For opening diameter, we report the mean absolute error (MAE) relative
to the measured diameter of 56\,cm.

At each receiver query $t_q$, we compared the latest estimate
delivered by the deadline with the reference in~\eqref{eq:ring-reference}
at $t_q$, even when the state timestamp $t$ preceded the query.
Ring-center error is the Euclidean distance between the two centers.
Angular error is $\arccos(|\hat{\mathbf n}^{\top}\mathbf n_{\mathrm{ref}}|)$
for the unoriented normal. We required a valid inertial
update and an accepted stereo measurement with an exposure age
of at most 1\,s. We compared
methods on common valid ring--query pairs and measured availability,
processing latency, and state age $t_q-t$.

\begin{figure*}[!t]
\centering
\includegraphics[width=\textwidth]{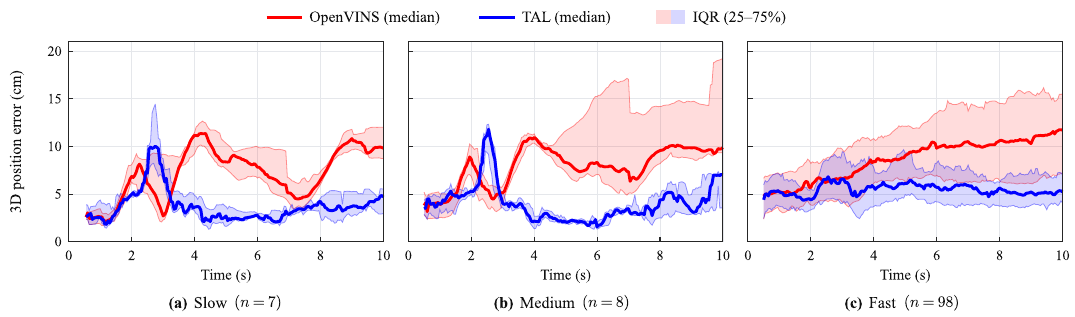}
\caption{3D position error during (a) slow, (b) medium, and (c) fast
maneuvers. Solid lines and shaded bands show the median and
interquartile range across trials with valid estimates at each time.
This figure and Table~\ref{tab:overall-localization}(a) use the same
113 trials.}
\label{fig:tal-speed}
\end{figure*}

\emph{Data splits.}
We split the 100 dual-ring recordings by sequence into a training
pool of 80, a validation set of 10, and a test set of 10. RAISE
and CAMS shared the validation and test sets, with two test
sequences per configuration. We trained the diameter regressor
without diameter labels on 50 recordings and evaluated it on the
remaining 50, including all ten policy test sequences.
\CamsTrainingLocation{} details the training and model selection
procedures for both policies.

\subsection[Self-Localization During Underwater Supermaneuvers]{Self-Localization During\\Underwater Supermaneuvers}
\label{sec:overall-localization}

After initial alignment to the map, OpenVINS~\citep{geneva2020openvins}
relied on visual--inertial odometry alone. Standard tag fusion
incorporated stereo observations of mapped AprilTags through the
same map filter as TAL. It used the standard OpenVINS tracker, a
fixed camera projection model, and an unconstrained six-degree-of-freedom
pose fit to the stereo tag corners.

We initially varied speed and the number of active axes, then
used the fast setting for subsequent trials. To test projection
refinement, we selected 22 five-axis trials with at least one full
second without visible tags. In nine of these trials, the tag
outage overlapped sustained yaw for at least 0.2\,s.

\emph{Overall localization accuracy.}
TAL achieved the lowest median whole-trajectory 3D position RMSE at
all three speed levels (Table~\ref{tab:overall-localization}(a)).
Across 113 trials, the median was 6.04\,cm for TAL, 34.1\% lower
than for OpenVINS and 21.0\% lower than for standard tag fusion.
TAL reduced position RMSE in 92 of 113 trials relative to OpenVINS
and in 91 relative to standard tag fusion. Median heading RMSE was
$1.31^\circ$ for OpenVINS, $1.11^\circ$ for standard tag fusion,
and $1.08^\circ$ for TAL.

\begin{samepage}
Around 2.6\,s, TAL's median position error briefly exceeded that
of OpenVINS during slow and medium maneuvers
(Fig.~\ref{fig:tal-speed}(a,b)). From 4 to 10\,s, TAL maintained a
lower median error at all three speeds. During fast maneuvers,
the median error of OpenVINS rose to nearly 12\,cm by 10\,s,
while TAL's remained near 5--6\,cm (Fig.~\ref{fig:tal-speed}(c)).
\par\end{samepage}

\begin{table}[!tb]
\centering
\caption{Self-localization during underwater supermaneuvers}
\label{tab:overall-localization}
\footnotesize
\renewcommand{\arraystretch}{1.16}
\setlength{\tabcolsep}{1.5pt}
\begin{tabular*}{\columnwidth}{@{\extracolsep{\fill}}lrrrr@{}}
\toprule
\multicolumn{5}{@{}l}{\textit{(a) Whole-run 3D position RMSE (cm)}}\\
Method & Slow (7) & Medium (8) & Fast (98) & All (113)\\
\midrule
OpenVINS & 8.01 & 8.42 & 9.31 & 9.17\\
Standard tag fusion & 7.49 & 7.86 & 7.63 & 7.65\\
TAL & \textbf{4.71} & \textbf{4.51} & \textbf{6.31} & \textbf{6.04}\\
\midrule
\end{tabular*}
\par\nointerlineskip
\setlength{\tabcolsep}{1.2pt}\begin{tabular*}{\columnwidth}{@{\extracolsep{\fill}}llrrrr@{}}
\multicolumn{6}{@{}l}{\textit{(b) Component ablations (cm)}}\\
Component & Metric & Off & On & Drop & Improved\\
\midrule
Replenishment & Disp. RMSE & 6.16 & \textbf{4.45} & 27.8\% & 7/9\\
Projection & 1\,s trans. RPE & 6.69 & \textbf{4.81} & 28.1\% & 21/22\\
Fixed tilt & 3D pos. RMSE & 9.34 & \textbf{7.16} & 23.3\% & 83/113\\
Fixed tilt & Height RMSE & 6.10 & \textbf{1.54} & 74.8\% & 110/113\\
\bottomrule
\end{tabular*}
\par\smallskip
\parbox{\columnwidth}{\footnotesize
Entries are medians across trials. In (b), Disp. denotes displacement
and trans. RPE denotes translational relative pose error. The first
two rows cover nine fast turns and 22 trials with tag outages,
respectively. The last two use single-wall observations from all
113 trials in (a).
Improved gives the fraction of eligible trials with lower error.
Drop is the relative reduction in the displayed medians.}
\end{table}

\begin{samepage}
\emph{Localization during landmark outages.}
We tested predictive replenishment on the nine fast turns, measuring
displacement from the last tag detection to the frame before
reacquisition. Predictive replenishment reduced
median displacement RMSE from 6.16 to 4.45\,cm
(27.8\%) relative to the standard OpenVINS tracker. The error fell
in seven of nine trials (Table~\ref{tab:overall-localization}(b)).
Both trackers used the same feature budget and refined the camera
projection model online.
\par\end{samepage}

With predictive replenishment enabled, we compared online
refinement with a fixed projection model. The median one-second
translational relative pose error fell from 6.69 to 4.81\,cm (28.1\%).
Of the 22 trials with natural tag outages, 21 showed lower error
with online refinement.

\begin{figure*}[!t]
\centering
\includegraphics[width=\textwidth]{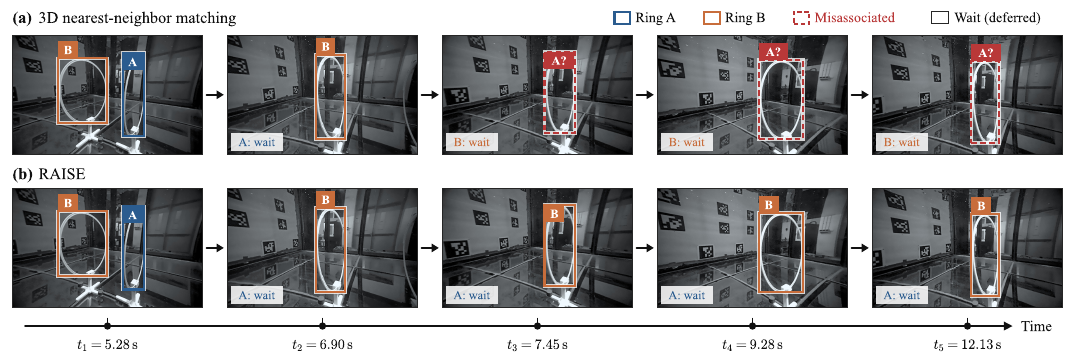}
\caption{Ring association as ring~A leaves the field of view.
Each column compares (a) 3D nearest-neighbor matching and (b) RAISE
at one of five selected exposures. Red dashed boxes mark incorrect
assignments. Wait labels identify tracks without a measurement update.}
\label{fig:raise-sequence}
\end{figure*}

\emph{Map alignment with single-wall observations.}
When all visible tags lie on one wall, an error in camera tilt can
bias the estimated height. Across 113 trials, we identified 423 intervals
with tags visible on only one wall and an absolute pitch of at least $10^\circ$. We compared
unconstrained stereo pose fitting with TAL's gravity-constrained
fit using the same visual frontend and map filter.

Fixing the tilt to the visual--inertial estimate at exposure had the
largest effect on height. Median height RMSE fell from 6.10 to
1.54\,cm (74.8\%), with improvements in 110 of 113 trials. Median
3D position RMSE fell from 9.34 to 7.16\,cm (23.3\%), with
improvements in 83 trials (Table~\ref{tab:overall-localization}(b)).

\subsection{Multi-Ring Association and Diameter Estimation}
\label{sec:raise-eval}

\emph{Multi-ring association.}
The Jetson Orin NX processed about 3.3 of the 60 stereo pairs
recorded each second. Between updates, a ring can leave its previous
bounding box or approach the last observed 3D position of a ring
that has left the image. We compared methods offline on the frames
selected during real-time replay of the ten test sequences, with
identical candidates and initial identities. Each detection could
update at most one track.

Stereo IoU scores each candidate by the overlap of its bounding box
with that of the track's last accepted observation, averaging the
intersection over union (IoU) across the two views. The 3D
nearest-neighbor baseline uses the Euclidean distance between the
corresponding ring centers. Both methods can wait. We chose the
waiting cost for each method to maximize validation F1. The
feedforward Double DQN also learns when to match or wait but lacks
the recurrent state that RAISE uses to retain track history.

\begin{table}[!t]
\centering
\caption{Multi-ring association and opening-diameter estimation}
\label{tab:raise-eval}
\footnotesize
\renewcommand{\arraystretch}{1.22}
\setlength{\tabcolsep}{1.6pt}
\begin{tabular*}{\columnwidth}{@{\extracolsep{\fill}}lrrrr@{}}
\toprule
\multicolumn{5}{@{}l}{\textit{(a) Association under onboard sampling}}\\
Method & F1 (\%) & \shortstack[r]{Correct\\matches} &
\shortstack[r]{Correct\\waits} & \shortstack[r]{Wrong\\matches}\\
\midrule
Stereo IoU & 71.78 & 496/691 & 68/101 & 195\\
3D nearest neighbor & 97.40 & 673/691 & 83/101 & 18\\
\midrule
Feedforward Double DQN & 98.48 & 680/691 & 91/101 & 10\\
RAISE ($r_{\rm wait}=-1$) & 97.93 & 663/691 & \textbf{101/101} & \textbf{0}\\
RAISE (ours) & \textbf{100.00} & \textbf{691/691} & \textbf{101/101} & \textbf{0}\\
\midrule
\end{tabular*}
\par\nointerlineskip
\begin{tabular*}{\columnwidth}{@{\extracolsep{\fill}}lrrrr@{}}
\multicolumn{5}{@{}l}{\textit{(b) Opening-diameter MAE (cm) by viewing angle $\alpha$}}\\
Method & $<30^\circ$ & $30^\circ\leq\alpha<60^\circ$ & $\geq60^\circ$ & All\\
\midrule
Contour fitting & 2.152 & 1.941 & 1.576 & 1.972\\
Temporal median & 2.125 & 2.001 & 1.536 & 1.962\\
Single-frame regression & 1.001 & 0.708 & 1.108 & 0.958\\
RAISE & \textbf{0.657} & \textbf{0.535} & \textbf{0.742} & \textbf{0.648}\\
\bottomrule
\end{tabular*}
\par\smallskip
\parbox{\columnwidth}{\footnotesize
In (a), we manually labeled rings A and B in selected images and
propagated the labels in both directions. Of 803 per-ring decisions
after initialization, 11 had unresolved reference identities.
We scored the remaining 792. F1 measures identity matching.
Correct waits are counted separately. In (b), the three decimal places
indicate how we round the sample means. They do not specify
measurement accuracy.}
\end{table}

\begin{samepage}
Matching by 3D distance reduced incorrect assignments from 195 with
stereo IoU to 18 and increased F1 from 71.78\% to 97.40\%
(Table~\ref{tab:raise-eval}(a)). Figure~\ref{fig:raise-sequence}
shows where distance alone fails. At $t_2$, both the nearest-neighbor
tracker and RAISE updated ring~B and waited for ring~A. At the three
exposures from $t_3$ to $t_5$, the nearest-neighbor tracker assigned
ring~B's observations to ring~A, leaving ring~B without updates.
RAISE used both tracks' histories to continue updating ring~B while
waiting for ring~A.
\par\end{samepage}

The feedforward Double DQN made 10 incorrect assignments and
achieved 98.48\% F1. Recurrent RAISE made none and achieved
100.00\% F1 (Table~\ref{tab:raise-eval}(a)). When no correct
candidate was available, the nearest-neighbor tracker waited in
83 of 101 decisions, the feedforward policy in 91, and RAISE
in all 101.

Both recurrent policies avoided incorrect assignments. With a
waiting reward of $-1$ when a correct pair was available, the
selected policy accepted 663 of 691 correct matches. The policy
trained with $-0.5$ accepted all 691.

\emph{Self-supervised diameter estimation.}
We evaluated diameter correction separately from association.
All methods used the same 56,632 unique contour fits from 50
held-out sequences. We fixed the stereo pairings and linked
successive fits using bounding boxes in both views
(Appendix~\ref{app:cams-training}). Trained without diameter
labels, the RAISE diameter estimator reduced MAE from 1.972\,cm
for contour fitting to 0.648\,cm (67.1\%). MAE fell in all 50
sequences (Table~\ref{tab:raise-eval}(b)).

The benefit of temporal aggregation depended on whether the fitted
diameters had been corrected. Taking the median of reliable raw fits
over the preceding 2\,s barely changed the MAE (1.962\,cm).
Single-frame regression alone reduced the MAE to 0.958\,cm. Applying
the same temporal median after regression further reduced the MAE
in 49 of 50 sequences. For the 12,886 observations with
$\alpha\geq60^\circ$, RAISE reduced the MAE from 1.576\,cm for
contour fitting to 0.742\,cm.
The MAE remained below 0.75\,cm in all three viewing-angle ranges.

\begin{figure*}[!t]
\centering
\includegraphics[width=\textwidth]{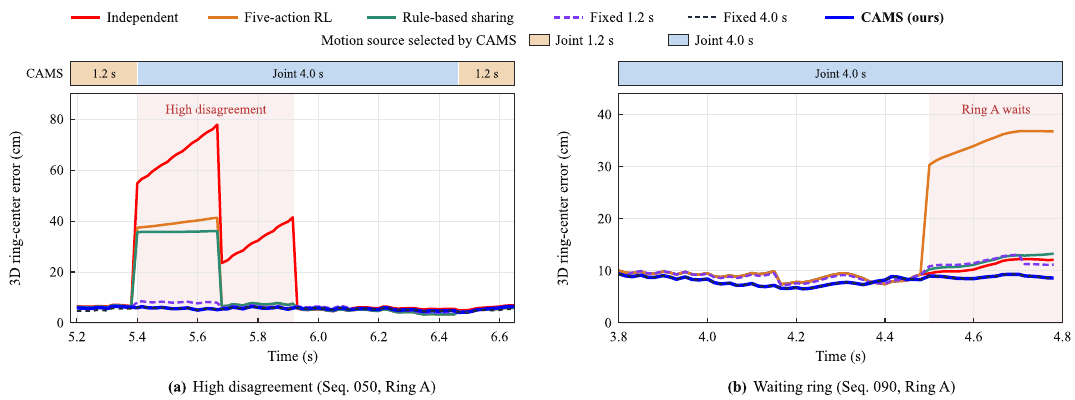}
\caption{3D ring-center error for ring~A under the four policies
in Table~\ref{tab:ring-query}(b) and the two fixed windows in
Table~\ref{tab:fixed-windows}. Shading marks (a) an interval of high
disagreement and (b) an interval when only ring~B receives new
observations. The bars show which window CAMS selected for joint estimation.}
\label{fig:cams-timeseries}
\end{figure*}

\subsection{Motion Compensation and Cooperative Localization}
\label{sec:cams-eval}
We replayed the ten dual-ring test sequences offline with the
same RAISE assignments, exposure times, and receiver deadlines
for all methods. The receiver scheduled queries at 60\,Hz,
using the first recorded IMU timestamp in each nonempty interval.
The 7,184 query times within the reference trajectories yielded
14,368 ring--query pairs.
Of these, 11,697 were valid for every method (81.41\% coverage).

\emph{Motion compensation between stereo updates.}
The hold baseline retains the last accepted stereo pose. The
gyroscope-only baseline integrates angular velocity from exposure
to the available state time $t$. Independent compensation also
estimates translation from each ring's own observations.

\begin{table}[!tb]
\centering
\caption{Motion compensation and cooperative ring localization}
\label{tab:ring-query}
\footnotesize
\setlength{\tabcolsep}{1.2pt}
\begin{tabular*}{\columnwidth}{@{\extracolsep{\fill}}lclrr@{}}
\toprule
\multicolumn{5}{@{}l}{\textit{(a) Overall ring-center error (cm)}}\\
Method & Rotation & Translation source & P95 & P99\\
\midrule
Hold last fit & No & None & 57.36 & 95.10\\
Gyroscope only & Yes & None & 30.04 & 38.19\\
Independent compensation & Yes & Individual ring & 15.59 & 34.73\\
CAMS (ours) & Yes & Adaptive selection & \textbf{13.71} & \textbf{19.43}\\
\midrule
\end{tabular*}
\par\nointerlineskip
\begin{tabular*}{\columnwidth}{@{\extracolsep{\fill}}lrrr@{}}
\multicolumn{4}{@{}l}{\textit{(b) Ring-center error under challenging conditions (cm)}}\\
& \multicolumn{2}{c}{High disagreement} & Waiting ring\\
\cmidrule(lr){2-3}\cmidrule(l){4-4}
Method & P95 & Worst 5\% mean & P95\\
\midrule
Independent compensation & 39.94 & 69.73 & 14.94\\
Rule-based sharing & 19.49 & 41.88 & 13.53\\
Five-action RL & 29.14 & 41.49 & 31.20\\
CAMS (ours) & \textbf{15.82} & \textbf{24.64} & \textbf{12.93}\\
\bottomrule
\end{tabular*}
\par\smallskip
\parbox{\columnwidth}{\footnotesize
We computed percentiles over valid ring--query pairs pooled across
the ten test sequences. High disagreement covers 2,126 queries from 64 decisions with
$e_{\rm pair}\geq3.70$\,cm in~\eqref{eq:pair-consistency}.
The threshold is the 75th percentile of validation residuals.
The worst 5\% mean averages the largest 5\% of errors in this subset
for each method. The waiting-ring column covers 340 queries for
the ring without a new observation during single-ring updates.}
\end{table}

Rotation compensation reduced the 95th percentile (P95) of
ring-center error from 57.36 to 30.04\,cm. Adding translation
estimated independently for each ring brought P95 to 15.59\,cm.
Adaptive motion selection in CAMS lowered it further to 13.71\,cm,
76.1\% below the error from holding the latest fit and 54.4\% below
that from rotation alone (Table~\ref{tab:ring-query}(a)). Relative
to independent compensation, the reduction was 12.1\% at P95
and 44.1\% at the 99th percentile (P99), where the error fell
from 34.73 to 19.43\,cm.

Camera translation leaves the ring normal unchanged. In a separate
evaluation of per-ring compensation on the Jetson Orin NX, gyroscope
propagation reduced the P95 angular error from $22.05^\circ$ to
$11.83^\circ$ at matched query times, a 46.3\% reduction relative
to holding the latest stereo fit.

\emph{Adaptive motion sharing across rings.}
Because both rings are stationary, observations of either ring can
constrain the camera translation used to update both tracks.
Rule-based sharing selects a motion source using fit quality and
consistency between the two motion estimates. The five-action
reinforcement learning (RL) policy can compensate independently,
apply rotation alone, share either ring's translation, or average
the two synchronized translations. CAMS adds two joint motion
estimates at different time scales and revises both the action
constraints and the training rewards.

In sequence~050 (Fig.~\ref{fig:cams-timeseries}(a)), CAMS switched
from 1.2 to 4.0\,s as the rings began to disagree and later switched
back. Ring~A's center error stayed near 6\,cm with CAMS and peaked
at 8.5\,cm with the fixed 1.2\,s window and 78\,cm with independent
compensation. In sequence~090 (Fig.~\ref{fig:cams-timeseries}(b)),
CAMS kept the 4.0\,s window throughout. While ring~A waited, its
error stayed near 9\,cm with CAMS and reached 13\,cm with the fixed
1.2\,s window and 37\,cm with the five-action policy.

The curves for CAMS and the fixed 4.0\,s window coincide in both shaded intervals.
Across the full test set, however, the two fixed windows reversed
their ranking. The 4.0\,s window gave a lower P95 under high
disagreement, while the 1.2\,s window gave a lower P95 for the
waiting ring. Adaptive selection with CAMS yielded the lowest
P95 in both conditions
(Appendix~\ref{app:fixed-windows}).

When the observed vector between ring centers disagrees with the
prediction from camera rotation, sharing an unreliable translation
estimate can spread the error to the other track. Under high
disagreement, P95 ring-center error fell from 39.94\,cm with
independent compensation to 19.49\,cm with rule-based sharing and
15.82\,cm with CAMS (Table~\ref{tab:ring-query}(b)). For the largest
5\% of errors, CAMS reduced the mean by 41.2\% relative to rule-based
sharing, from 41.88 to 24.64\,cm.

When only one ring receives a new observation, the other track must
propagate an older measurement using the estimated camera motion.
For this waiting ring, P95 was 14.94\,cm with independent compensation,
13.53\,cm with rule-based sharing, and 12.93\,cm with CAMS. The
five-action policy gave the highest P95 at 31.20\,cm. Relative to
that policy, CAMS reduced P95 by 58.6\% for the waiting ring and
45.7\% under high disagreement.

\subsection{Onboard Computational Performance}
\label{sec:onboard-performance}
On the Jetson Orin NX, optimizing the stereo pipeline increased
the visual update rate from 1.59 to approximately 3.3\,Hz during
real-time replay of ten dual-ring sequences. The fraction of queries
with valid pose estimates for both rings rose from 31.21\% to 70.70\%.

The optimized pipeline screens stereo candidate pairs, extracts
visible arcs directly, and expands the search over initial poses
only when the initial fit is unreliable. These changes reduced median
geometric reconstruction time by 65.2\%, from 419.9 to 146.3\,ms.
Median processing time for the full visual pipeline fell from
566.4 to 259.8\,ms. To limit the time images spent in the queue,
we kept only the newest stereo pair awaiting processing. We observed
no sustained backlog during replay.
In a separate onboard timing experiment, diameter correction added
a median of 0.35\,ms.

Visual updates still arrived hundreds of milliseconds apart. In the
per-ring Jetson experiment in Section~\ref{sec:cams-eval}, the median
time from image exposure to receiver query was 446.75\,ms. Inertial
measurements after exposure allowed the system to propagate the ring
pose to a more recent time. The median interval between the timestamp
of this propagated state and the query was 15.07\,ms.

%% file: sections/arxiv/cams_training.tex
\subsection*{Policy training and identity association}
We index the 20 recordings within each of the five configurations
separately. Both policies used recordings
7--8 for validation and 9--10 for testing. RAISE used the other
16 recordings per configuration for training. For CAMS, we set
aside three of these 80 recordings for initialization sensitivity
analysis, leaving 77 for fine-tuning (Table~\ref{tab:policy-training}).
These were recording 2 of configuration 2 and recording 1 of
configurations 4 and 5.

\begin{table}[!ht]
\centering
\caption{Training settings for the two recurrent policies}
\label{tab:policy-training}
\footnotesize
\setlength{\tabcolsep}{2pt}
\begin{tabular*}{\columnwidth}{@{\extracolsep{\fill}}lrr@{}}
\toprule
Setting & RAISE & CAMS\\
\midrule
Training sequences & 80 & 77\\
Validation / test sequences & 10 / 10 & 10 / 10\\
Random seeds & 17 & 17, 29, 43\\
Epochs per seed & 40 & 40\\
Optimizer & AdamW & AdamW\\
Learning rate & $10^{-4}$ & $10^{-3}$\\
Weight decay & $10^{-2}$ & $10^{-3}$\\
Batch size & 4 clips & 8 sequences\\
Target update interval (steps) & 200 & 25\\
Discount per 0.2\,s & 0.95 & 0.95\\
Selected seed / epoch & 17 / 21 & 43 / 6\\
\bottomrule
\end{tabular*}
\end{table}

A shared encoder with two 64-unit ReLU layers processes each
stereo candidate. For each track, we concatenate the elementwise
maximum over candidates with three track features and pass the
67 inputs to a 128-unit GRU. Both tracks use the same GRU weights.
A 64-unit layer combines the two hidden states in track order.
The wait head uses this context alone. The match head also receives
the encoding of the candidate it scores.

We trained with AdamW~\citep{loshchilov2019adamw} and a replay
buffer of 50,000 transitions. Each replay clip
starts with 16 steps that reconstruct the recurrent states of the
online and target networks. We apply a smooth $\ell_1$ loss over
the next 48 steps wherever the reference identity is known.
The feedforward baseline uses batches of 32 individual transitions.
For the waiting-reward ablation, we retained the recurrent training
settings and changed the reward for waiting with a correct candidate
available from $-0.5$ to $-1$.

On the validation set, we required the fraction of incorrect matches
among all accepted matches to be at most 0.3\%. For each ring, we
divided the number of correct matches by the number of decisions
with a correct candidate. We maximized the lower of the two ratios,
breaking ties by their sum and then by fewer incorrect matches.
This selected epoch 21 for RAISE and epoch 7 for the $-1$ variant.

\subsection*{Ring segmentation}
Using Ultralytics 8.4.211, we fine-tuned YOLO11n-seg from pretrained weights for 150 epochs
with AdamW, batches of eight, and a training image size of 640 pixels.
We replicated grayscale intensities across three channels.
The training set contained 438 images including augmented copies
(306 single-ring and 132 dual-ring images). The validation set
contained 27 and six images, respectively. We froze the final
checkpoint for all comparisons.

Neither split used images from the policy validation or test
recordings. The diameter split applies to the regressor. Of its 50
evaluation recordings, 26 supplied images for segmenter training
and two for segmenter validation.

\subsection*{Diameter correction}
The diameter regressor used recordings 11--20 of each configuration
for fitting and 1--10 for evaluation. We retained unique fits with
$\alpha<80^\circ$, arc coverage of at least 60\%, contour RMS
residual below 1.5 pixels, and depth above 0.60\,m. This gave
53,653 observations across 100 ring tracks. For a log-diameter
residual $r$ in~\eqref{eq:diameter-bias}, we initialized all weights
to one and performed 15 weighted least-squares solves, updating
the weight to $[1+(r/0.01)^2]^{-1/2}$ after each solve.
For features $(z,\rho^2,\sin^2\alpha,\sin^4\alpha)$ with $z$ in
meters, the fitted coefficients were
\[
\boldsymbol\beta^\star\! \simeq\!
(-0.022740,-0.043296,-0.055728,0.087547)^\top .
\]
The choice of feature origin matters at inference. Translating
all features by a constant vector $\mathbf h$ leaves
$\Delta\mathbf x$ in~\eqref{eq:diameter-bias} unchanged but
multiplies the corrected diameters by
$\exp(-{\boldsymbol\beta^\star}^{\top}\mathbf h)$ for fixed
coefficients. We therefore use optical-axis depth in meters from
the left optical center, radial distance from the principal point,
and the viewing angle in Fig.~\ref{fig:teaser}. We define the feature
origin algebraically, outside the observed depth range.

Table~\ref{tab:raise-eval}(a) evaluates association at
exposures selected by the Jetson. Panel (b) isolates diameter
correction on 56,632 observations from 50 held-out recordings.
For this comparison, all methods used the same stereo pairings
and contour fits. We linked successive fits using bounding boxes
in both views and started a new history after a gap longer than
0.15\,s. Below $75^\circ$, the temporal median admits fits
with at least 60\% arc coverage and at most 1.5 pixels RMS residual.
At $75^\circ$ and above the limits are 50\% and 0.85 pixels. We use the
current correction alone if fewer than five qualifying samples
remain in the 2\,s window. If the current corrected diameter differs
from the median by more than 30\%, we clear the history and return
the current correction.

\begin{table*}[!t]
\centering
\caption{Inputs to the recurrent policies}
\label{tab:policy-inputs}
\footnotesize
\setlength{\tabcolsep}{2.4pt}
\renewcommand{\arraystretch}{1.09}
\begin{tabular*}{\linewidth}{@{\extracolsep{\fill}}lcll@{}}
\toprule
Feature group & Dim. & Units and scaling & Missing values or defaults\\
\midrule
\multicolumn{4}{@{}l}{\textit{RAISE, per candidate and track (37)}}\\
Valid candidate, center, offset, prediction residual & 10 & flag, three 3D vectors (m) & Mask empty slots\\
Absolute normal dot product, RMS, arc coverage, age & 4 & unitless, px/5, fraction, s & Coverage $-1$ if unknown\\
Box center, log height, log height ratio in each eye & 8 & $x/960,y/600,\log(h/200),\log(h/h')$ & Log ratio zero if alone\\
Change from initial box features & 8 & same units as above & Zero at initialization\\
Box centers relative to recent mean & 4 & normalized image coordinates & Use up to three accepted fits\\
Initialized, track age, exposure interval & 3 & flag, s (cap 8), s & Zero before initialization\\
\addlinespace[2pt]
\multicolumn{4}{@{}l}{\textit{CAMS, per ring (21)}}\\
Active, age, match value minus wait value, new fit & 4 & flag, s, value, flag & Zero value gap on wait\\
RMS, arc coverage, absolute aligned normal dot product & 3 & px/2, fraction, unitless & Zero on wait\\
Prediction available, two errors and their difference & 4 & flag, $10\times$ m & Zero without prediction\\
Velocity available, vector, speed, dispersion & 6 & flag, m/s, m/s, $4\times$ m/s & Zero without velocity\\
Sample count, gravity, last velocity, unused history & 4 & $\min(n/3,1)$, three flags & Zero if absent\\
\addlinespace[2pt]
\multicolumn{4}{@{}l}{\textit{CAMS, shared (7)}}\\
Exposure interval, angular speed, specific force norm & 3 & s, rad/s, multiples of $g$ & First interval zero\\
Pair available, pair error, velocity gap, box overlap & 4 & flag, $10\times$ m, $2\times$ m/s, fraction & Zero if unavailable\\
\addlinespace[2pt]
\multicolumn{4}{@{}l}{\textit{CAMS, per window (8) and per incoming ring prediction (3)}}\\
Fit available, observation count, mean weight & 3 & flag, $n/16$, unitless & Zero without fit\\
Median residual, largest and smallest current residuals & 3 & $20\times$ m, $10\times$ m, $10\times$ m & Zero without fit\\
Maximum velocity gap, acceleration correction norm & 2 & $2\times$ m/s, $5\times$ m/s$^2$ & Zero if unavailable\\
Available, age, gap to independent prediction & 3 & flag, s, $10\times$ m (cap 10) & Zero without prediction\\
\bottomrule
\end{tabular*}\par\smallskip
\parbox{\linewidth}{Flags are binary. RMS denotes the contour residual. RAISE clips its first 14 features to $[-8,8]$.
For box height $h$, $h'$ denotes the nearest other detection's height in the same image.
RAISE predicts the center using the last accepted displacement rate for at most 0.4\,s.
CAMS compares independent and rotation-only predictions, subtracting the former error from the latter.
Box overlap is the larger of the two intersections normalized by the smaller box area in each eye.
The window velocity gap compares joint and independent estimates. CAMS clips its 49 observation features to $[-10,10]$
and its 16 window features to $[0,10]$.}
\end{table*}

\subsection*{Motion-source selection}
We froze the RAISE assignments and waits before training CAMS.
We trained the five-action policy on the same 77 recordings
used for fine-tuning, with seed 17 and 40 epochs. We selected the
epoch with the lowest pooled validation P95 of ring-center error,
breaking ties by the lower median. The epoch 24 checkpoint
initialized the shared encoder, GRU, and original action heads.

Table~\ref{tab:policy-inputs} lists the inputs to both policies. Each ring contributes 21 features, augmented
by seven common features. The encoder maps these inputs through
32 and 24 units to a shared 24-unit GRU. A 32-unit layer combines
the encoder output and GRU state with the availability, age, and
displacement of the previous prediction relative to independent
compensation, and a flag for directional sharing. The two 32-dimensional
track representations enter the new branch through their mean
and absolute difference. Three action-availability flags complete
the 67 inputs invariant to ring order. Eight more features per
window give 83 inputs to the new branch, whose two hidden layers
have 48 and 24 units. We fine-tuned all weights.

At each decision we replayed every admissible action from each
reachable state using the reward in~\eqref{eq:cams-reward}.
The online network chooses the next action and
the target network evaluates it. Let $d_a$ be the difference between
the predicted value and this Double DQN target for action $a$, and
let $d_0$ denote the same quantity for independent compensation.
The loss averaged over legal actions is
\[
\frac{1}{|\mathcal A|}\sum_{a\in\mathcal A}
\left[h_{0.15}(d_a)+0.75h_{0.10}(d_a-d_0)\right],
\]
where $h_b$ is the smooth $\ell_1$ loss with transition at $b$.
The second term trains the value difference that determines whether
to switch away from independent compensation. For reward range
$\Delta r$ across actions, the state weight is
$1+2\Delta r/(1+\Delta r)$. We double it for high disagreement or
a single-ring update and divide by the number of reachable states
at that decision. A decision with no valid queries has zero immediate
reward for every action.

\subsection*{Validation for CAMS}
A low mean error can mask large errors on a waiting ring. After
each epoch we pooled validation errors in centimeters over all
valid ring--query pairs and separately over the high-disagreement
and waiting-ring subsets in Section~\ref{sec:cams-eval}.
For each group $g$ (all, high, or wait) with $n_g$ errors, let $T_g$ be the mean of the
largest $\lceil0.05n_g\rceil$ errors. We minimized
\begin{equation}
\begin{aligned}
S_g&=0.30\,\mathrm{mean}_g+0.30\,\mathrm{P95}_g+0.40\,T_g,\\
S&=0.50S_{\mathrm{all}}+0.35S_{\mathrm{high}}+0.15S_{\mathrm{wait}}.
\end{aligned}
\label{eq:cams-validation}
\end{equation}
Seed 43 at epoch 6 gave the lowest score across all seeds and epochs.
We used this single checkpoint for Table~\ref{tab:ring-query}
and Appendix~\ref{app:fixed-windows}.

%% file: sections/arxiv/motion_selection.tex
The 1.2\,s and 4.0\,s joint estimates are two of the seven
motion sources available to CAMS. We evaluated each window in
isolation by selecting its estimate whenever available and
falling back to independent compensation otherwise. Both
ablations used the same RAISE assignments, exposure times,
receiver deadlines, and valid queries as Table~\ref{tab:ring-query}.

\begin{table}[!ht]
\centering
\caption{Fixed-window and adaptive ring-center errors (cm)}
\label{tab:fixed-windows}
\footnotesize
\setlength{\tabcolsep}{1.3pt}
\begin{tabular*}{\columnwidth}{@{\extracolsep{\fill}}lrrrrr@{}}
\toprule
& \multicolumn{2}{c}{Overall} & \multicolumn{2}{c}{High disagreement} & Waiting ring\\
\cmidrule(lr){2-3}\cmidrule(lr){4-5}\cmidrule(l){6-6}
Method & P95 & P99 & P95 & Worst 5\% mean & P95\\
\midrule
Independent & 15.59 & 34.73 & 39.94 & 69.73 & 14.94\\
Fixed 1.2\,s & 14.74 & 20.85 & 25.00 & 38.05 & 13.21\\
Fixed 4.0\,s & 13.90 & 19.65 & 16.50 & 29.78 & 14.93\\
CAMS & \textbf{13.71} & \textbf{19.43} & \textbf{15.82} & \textbf{24.64} & \textbf{12.93}\\
\bottomrule
\end{tabular*}
\end{table}

The better window depended on the observation history
(Table~\ref{tab:fixed-windows}). Under high disagreement, the
4.0\,s window yielded a lower P95 than the 1.2\,s window
(16.50 vs.\ 25.00\,cm). For the waiting ring, the 1.2\,s window
yielded a lower P95 (13.21 vs.\ 14.93\,cm). CAMS achieved
15.82 and 12.93\,cm in the two conditions, respectively.

Over all queries, the 4.0\,s window and CAMS had similar median
errors (6.37 and 6.38\,cm) and P95 errors (13.90 and 13.71\,cm).
The difference was larger in the upper tail under high disagreement.
CAMS reduced the mean of the largest 5\% of errors by 17.3\%
relative to the 4.0\,s window, from 29.78 to 24.64\,cm.

\begin{table}[!ht]
\centering
\caption{Motion sources selected by CAMS (decision counts)}
\label{tab:source-counts}
\footnotesize
\setlength{\tabcolsep}{1.5pt}
\begin{tabular*}{\columnwidth}{@{\extracolsep{\fill}}lrrr@{}}
\toprule
Action & All & High disagreement & Single-ring update\\
\midrule
Independent & 113 & 1 & 51\\
Rotation only & 10 & 2 & ---\\
Share A & 38 & 4 & 3\\
Share B & 24 & 0 & 9\\
Mean & 0 & 0 & ---\\
Joint 1.2\,s & 115 & 12 & 21\\
Joint 4.0\,s & 121 & 45 & 30\\
\midrule
Total & 421 & 64 & 114\\
\bottomrule
\end{tabular*}
\par\smallskip
\parbox{\columnwidth}{\footnotesize
Each exposure contributes one decision to the first column.
The other columns are subsets. A dash denotes an unavailable
action. A zero denotes no selections.}
\end{table}

CAMS selected the 4.0\,s estimate in 45 of 64 high-disagreement
decisions (70.3\%), compared with 121 of 421 decisions overall
(28.7\%). With a single-ring update, the most frequent choice was
independent compensation (51 of 114 decisions). This action keeps
the waiting ring's preceding motion source and updates the visible
ring independently. The averaging action requires two current
velocity estimates, and the policy never selected it on these tests.

Table~\ref{tab:source-counts} counts decisions at exposure times.
A decision can govern several receiver queries or none. The
114 single-ring updates account for 340 valid queries of the
waiting ring in Table~\ref{tab:ring-query}(b). This subset excludes
queries for the ring that received the new fit.

\subsection*{Rule-based motion sharing}
The rule in Table~\ref{tab:ring-query}(b) uses the five original
actions. Let $\tilde{\mathbf v}_{i,k}$ denote the componentwise
median in~\eqref{eq:ring_velocity} before projection onto the
1\,m/s ball. The rule uses these unclipped estimates for both
the velocity comparison and the score below. It first averages the two translations when both velocities
are available, their difference has norm below 0.25\,m/s,
and the pair residual is below 0.10\,m (set to zero without a
previous joint observation). For each current fit it
computes the score
\[
Q_i^{\rm rule}=e_i+0.03f_i+0.2s_i+0.25[\|\tilde{\mathbf v}_{i,k}\|-1]_+ .
\]
Here $e_i$ is the distance in meters from the predicted center
to the new fit, $f_i$ the RMS contour residual in pixels, and
$s_i$ the median distance of the velocity samples from their
componentwise median in m/s. An unavailable prediction contributes
zero distance. Without a velocity estimate the last two terms vanish.

If averaging fails the test, the rule shares an eligible ring's
motion when its score is below 0.25 and the other ring either lacks
a current velocity or scores more than 0.05 higher. Failing that, it
uses rotation alone if both rings have new fits and both scores
exceed 0.25. Otherwise it uses independent compensation.

%% file: sections/arxiv/reference_trajectory.tex
\subsection*{Tank geometry and ring references}
We measured the distances from the platform origin to the tank
walls to express the platform trajectory and both ring centers
in the same map frame $W$. For each trajectory, we placed the
rings at the prescribed distances from the walls using waterproof
rulers fixed underwater. The measured offsets and the known
dimensions of the rings and their supports located the physical
centers with millimeter-level precision. The estimator received
neither the ring dimensions nor the reference poses.

\subsection*{Axis commands and encoder feedback}
The controller uses incremental position--velocity--time (PVT)
commands for translation along three axes, yaw $B$, and pitch $C$.
For one axis, a segment specifies displacement $\Delta q$, terminal
velocity $v_1$, and duration $h$. The starting position $q_0$ and
velocity $v_0$ come from the preceding segment. With $u$ the elapsed
fraction of the segment, the programmed cubic is
\begin{equation}
\begin{aligned}
q(u)={}&q_0+(3u^2-2u^3)\Delta q\\
 &+h(u^3-2u^2+u)v_0+h(u^3-u^2)v_1 .
\end{aligned}
\label{eq:platform-pvt}
\end{equation}
Its velocity is $h^{-1}dq/du$. For the incremental trajectory
files, the controller supplies the segment durations. Summing
the displacement increments gives the commanded axis positions.

We use the encoder feedback from each trial to compute its
reference trajectory. We subtract the median of the first 50
readings from each position channel and divide by its scale.
The scales for $X,Y,XX,Z$ are 1008, 1003, 1000, and 26214.4
counts/mm, respectively. Both angular channels use 18204.44
counts/degree. The two longitudinal channels add after conversion.
We convert $(X+XX,Y,Z)$ to the displacement $\mathbf d$ in meters
and the two angles to radians. The kinematics below take these
five axis coordinates as input.

\subsection*{Position and velocity of the optical center}
Let $\mathbf p_0$ be the initial position of the platform reference
point in $W$. In the zero-angle platform frame, let
$\mathbf a$ and $\mathbf b$ be points on the yaw and pitch axes,
and let $\mathbf c_0$ be the left optical center. The mounting
geometry gives $\mathbf a=(0,-91.25,245.2)^\top$\,mm and
$\mathbf b=(0,0,245.2)^\top$\,mm. We convert all offsets to meters
before applying the rotations. The yaw stage carries the pitch
stage. With $Y=R_z(-B)$, $P=R_y(C)$ and zero-angle camera
orientation $R_0$, the reference pose is
\begin{equation}
\begin{aligned}
\mathbf r_1&=Y(\mathbf b-\mathbf a),\qquad
\mathbf r_2=YP(\mathbf c_0-\mathbf b),\\
\mathbf p_{WC}&=\mathbf p_0+\mathbf d+\mathbf a
+\mathbf r_1+\mathbf r_2,\\
R_{WC}&=YPR_0 .
\end{aligned}
\label{eq:platform-pose}
\end{equation}
Here $\mathbf p_0$, $\mathbf c_0$, and $R_0$ follow the initial
position and mounting configuration of the recording. The sign
of $B$ reflects clockwise-positive platform yaw.

Differentiating~\eqref{eq:platform-pose} gives the velocity of
the left optical center. With $\mathbf e_y,\mathbf e_z$ the
coordinate unit vectors,
\begin{equation}
\begin{aligned}
\boldsymbol\omega_B&=-\dot B\mathbf e_z,\qquad
\boldsymbol\omega_C=\dot C\,Y\mathbf e_y,\\
\dot{\mathbf p}_{WC}
&=\dot{\mathbf d}+\boldsymbol\omega_B\times(\mathbf r_1+\mathbf r_2)
+\boldsymbol\omega_C\times\mathbf r_2 .
\end{aligned}
\label{eq:platform-velocity}
\end{equation}
Even with the translation axes fixed, both rotations can move
the camera. The second and third terms quantify this contribution
for yaw and pitch, respectively.

\subsection*{Hardware triggering and time synchronization}
The Jetson Orin NX subscribes to the stereo and IMU streams
with recording paused. The platform host issues an I/O trigger.
Both devices timestamp the rising edge. The Jetson resumes
recording and returns its timestamp to the host, which computes
the clock offset from the two timestamps. The falling edge
stops recording.

\subsection*{Time alignment for offline evaluation}
CPU scheduling delays on the Jetson sometimes reduced the recorded
IMU rate below 200\,Hz, so we used the actual sample timestamps.
We refined the trigger offset when platform motion reliably
matched the inertial measurements. All methods shared the same
alignment per trial.

For exposures or receiver queries between reference samples,
we interpolated camera position linearly and orientation by
spherical linear interpolation of unit quaternions.

\subsection*{Ring-center error at the receiver}
For Table~\ref{tab:ring-query}, each query used the latest
readout completed before its callback began. That readout used
only stereo fits completed by the start of its own update.
Propagation required a continuous IMU segment from the propagation
origin to $t$. A missing or expired readout counted against
availability. For a valid estimate $\hat{\mathbf c}_i^C(t\mid t_q)$,
we evaluated~\eqref{eq:ring-reference} at $t_q$ and computed
\[
e_i(t_q)=\bigl\|\hat{\mathbf c}_i^C(t\mid t_q)
-\mathbf c_{i,\mathrm{ref}}^C(t_q)\bigr\|_2 .
\]
The 1\,s validity limit applies to the age $t_q-t_k$ of the
last accepted exposure for ring $i$.
The state age $t_q-t$ measures how far the estimate lags the query.
All methods were scored on the same valid ring--query pairs.

\subsection*{Single-wall localization error}

For the single-wall ablation in Table~\ref{tab:overall-localization}(b),
let $T_{jm}$ and $E_{jm}$ be the duration and mean squared error
of interval $m$ in trial $j$. The trial contributes one value,
\[
\mathrm{RMSE}_j=
\left(\frac{\sum_m T_{jm} E_{jm}}{\sum_m T_{jm}}\right)^{1/2}.
\]
We report the median across trials. This weights intervals by
duration within each trial and gives each trial equal weight.

%% file: sections/arxiv/motion_derivations.tex
\subsection*{Velocity from two observations of one ring}
Write $\mathbf p_I(s)$ for the IMU origin in the common local
axes of Section~VI-B and $\mathbf m_i$ for a fixed ring center
in those axes. The camera optical center is
$\mathbf p_I(s)+S_s\boldsymbol\ell$. Thus in the absence of
measurement error,
\begin{equation}
\mathbf m_i=\mathbf p_I(t_j)+
\underbrace{S_{t_j}(R_{IC}\mathbf c_{i,j}+\boldsymbol\ell)}
_{\mathbf y_{i,j}} .
\label{eq:stationary-anchor}
\end{equation}
Subtracting two observations of ring $i$ cancels $\mathbf m_i$
and gives the IMU displacement $\mathbf y_{i,j}-\mathbf y_{i,k}$
over $[t_j,t_k]$.

Let $\delta=t_k-t_j>0$. Integrating velocity backward from $t_k$
and exchanging the order of integration gives
\begin{equation}
\begin{aligned}
\mathbf p_I(t_k)-\mathbf p_I(t_j)
&=\int_{t_j}^{t_k}\!\left(\mathbf v_k-
\int_u^{t_k}\mathbf a_s\,ds\right)du\\
&=\delta\mathbf v_k-
\int_{t_j}^{t_k}(s-t_j)\mathbf a_s\,ds .
\end{aligned}
\label{eq:velocity-integral}
\end{equation}
Solving for $\mathbf v_k$ yields each velocity sample
in~\eqref{eq:ring_velocity}. The factor $(s-t_j)/\delta$ accounts
for the fraction of the interval preceding the acceleration at
$s$. Over the subsequent propagation interval, the optical center
moves by the IMU displacement plus
$(S_t-S_{t_k})\boldsymbol\ell$. Expressing the negative of that
displacement in the current camera axes gives
\eqref{eq:ring_readout} with the displacement bound in Section~VI-B.

\subsection*{Joint fit over a window}
For a fixed window ending at $t_k$, let $\mathbf a_s$ use the
gravity estimate at $t_k$. We model the corrected acceleration as
$\mathbf a_s-\delta\mathbf g$ with constant $\delta\mathbf g$
in the common axes. Define $\tau_j=t_j-t_k\leq0$ and
\begin{equation}
\mathbf z_{i,j}=\mathbf y_{i,j}
+\int_{t_j}^{t_k}(s-t_j)\mathbf a_s\,ds .
\label{eq:integrated-center}
\end{equation}
We hold each IMU sample until the next and rotate specific force
using the orientation at the midpoint of the integration step.
A gap exceeding 0.10\,s starts a new segment. Joint fits require
at least 0.25\,s of inertial history and a nonzero integrated
specific force to estimate the gravity direction.

Substituting the corrected acceleration into
\eqref{eq:velocity-integral} yields
\begin{equation}
\mathbf z_{i,j}=\mathbf b_i-\tau_j\mathbf v_k
+\tfrac12\tau_j^2\delta\mathbf g+\mathbf r_{i,j},
\label{eq:stacked-center}
\end{equation}
where $\mathbf b_i=\mathbf m_i-\mathbf p_I(t_k)$.
Each ring has its own intercept even when only the other ring
is visible at $t_k$. The linear and quadratic coefficients are
common to all rings in the window.

Let $m$ be the number of rings observed in this window and
$\mathbf e_i$ the corresponding $m$-dimensional indicator vector.
Stack the observations as rows of $Z$ and form a design matrix $X$
with row
\[
X_{i,j}=[\,\mathbf e_i^\top\quad \tau_j\quad \tfrac12\tau_j^2\,].
\]
The rows of the coefficient matrix $H$ are the $m$ transposed
intercepts, $-\mathbf v_k^\top$, and $\delta\mathbf g^\top$.
The negative velocity row is the apparent velocity of a stationary
center in the common axes. With this convention $Z-XH$ stacks
the residuals in~\eqref{eq:joint-motion}.

For $s=\|\mathbf r_{i,j}\|_2^2$, differentiating the Cauchy loss
gives $\rho_\sigma'(s)=(1+s/\sigma^2)^{-1}$. Starting with $W_0=I$,
we perform six iterations. At iteration $l$, solve
\begin{equation}
(X^\top W_l X+\Lambda)H_{l+1}=X^\top W_l Z,
\label{eq:weighted-joint}
\end{equation}
where $\Lambda=\operatorname{diag}(\mathbf 0_m,\lambda_v,\lambda_g)$.
Each diagonal entry in the next weight matrix is
\[
(W_{l+1})_{rr}=
\left(1+\frac{\|Z_{r,:}-X_{r,:}H_{l+1}\|_2^2}{\sigma^2}\right)^{-1}.
\]
Each 3D observation receives one weight across all axes.
The positive penalties on velocity and acceleration correction,
together with at least one positive-weight observation per
intercept, ensure a unique solution at each iteration.

If the entire window contains observations of only one ring,
$m=1$ and each row of $X$ reduces to
$[1,\tau_j,\tfrac12\tau_j^2]$. The same reweighting and
regularization then fit a single ring's motion over time.
A ring missing only at the current exposure still contributes
its earlier observations and retains its own intercept.

\subsection*{Propagating the joint estimate}
At $\tau_j=0$ the motion terms in~\eqref{eq:stacked-center}
vanish. The intercept $\mathbf b_i$ thus gives the fitted
ring center relative to the IMU origin at $t_k$, even if only
the other ring was observed then. Subtracting the lever arm
and rotating into camera axes gives the starting center in
Section~VII-B. A ring without an eligible intercept keeps its
previous motion source.

The 1.2 and 4.0\,s windows bound the history used for fitting.
The 1\,s validity limit still runs from each ring's own last
accepted exposure.

Simultaneous observations of two rings share the motion terms
in~\eqref{eq:stacked-center}. Their difference tests consistency
in~\eqref{eq:pair-consistency}. Translation follows from changes
within each track over time.

%% file: main_arxiv.bbl
\begin{thebibliography}{38}
\providecommand{\natexlab}[1]{#1}
\providecommand{\url}[1]{\texttt{#1}}
\expandafter\ifx\csname urlstyle\endcsname\relax
  \providecommand{\doi}[1]{doi: #1}\else
  \providecommand{\doi}{doi: \begingroup \urlstyle{rm}\Url}\fi

\bibitem[Aharon et~al.(2022)Aharon, Orfaig, and Bobrovsky]{aharon2022botsort}
Nir Aharon, Roy Orfaig, and Ben-Zion Bobrovsky.
\newblock {BoT-SORT}: Robust associations multi-pedestrian tracking.
\newblock arXiv:2206.14651, 2022.

\bibitem[Barron(2019)]{barron2019robust}
Jonathan~T. Barron.
\newblock A general and adaptive robust loss function.
\newblock In \emph{Proceedings of the IEEE/CVF Conference on Computer Vision
  and Pattern Recognition (CVPR)}, pages 4331--4339, 2019.

\bibitem[Bauschmann et~al.(2023)Bauschmann, Duecker, Alff, and
  Seifried]{bauschmann2023apriltag}
Nathalie Bauschmann, Daniel~A. Duecker, Thies~L. Alff, and Robert Seifried.
\newblock Evaluation of underwater {AprilTag} localization for highly agile
  micro underwater robots.
\newblock In \emph{2023 IEEE/RSJ International Conference on Intelligent Robots
  and Systems (IROS)}, pages 9926--9932, 2023.
\newblock \doi{10.1109/IROS55552.2023.10341764}.

\bibitem[Bian et~al.(2019)Bian, Li, Wang, Zhan, Shen, Cheng, and
  Reid]{bian2019scale}
Jia-Wang Bian, Zhichao Li, Naiyan Wang, Huangying Zhan, Chunhua Shen, Ming-Ming
  Cheng, and Ian Reid.
\newblock Unsupervised scale-consistent depth and ego-motion learning from
  monocular video.
\newblock In \emph{Advances in Neural Information Processing Systems},
  volume~32, 2019.

\bibitem[Carlone and Karaman(2017)]{carlone2016anticipation}
Luca Carlone and Sertac Karaman.
\newblock Attention and anticipation in fast visual-inertial navigation.
\newblock In \emph{2017 IEEE International Conference on Robotics and
  Automation (ICRA)}, pages 3886--3893, 2017.
\newblock \doi{10.1109/ICRA.2017.7989448}.

\bibitem[Cho et~al.(2014)Cho, van Merri{\"e}nboer, Gulcehre, Bahdanau,
  Bougares, Schwenk, and Bengio]{cho2014gru}
Kyunghyun Cho, Bart van Merri{\"e}nboer, Caglar Gulcehre, Dzmitry Bahdanau,
  Fethi Bougares, Holger Schwenk, and Yoshua Bengio.
\newblock Learning phrase representations using {RNN} encoder--decoder for
  statistical machine translation.
\newblock In \emph{Proceedings of the 2014 Conference on Empirical Methods in
  Natural Language Processing (EMNLP)}, pages 1724--1734, 2014.
\newblock \doi{10.3115/v1/D14-1179}.

\bibitem[Delama et~al.(2026)Delama, Scheiber, Ge, Hamel, Weiss, and
  Mahony]{delama2026delay}
Giulio Delama, Martin Scheiber, Yixiao Ge, Tarek Hamel, Stephan Weiss, and
  Robert Mahony.
\newblock Galilean state estimation for inertial navigation systems with
  unknown time delay.
\newblock In \emph{Proceedings of Robotics: Science and Systems}, 2026.
\newblock \doi{10.15607/RSS.2026.XXII.130}.

\bibitem[Duecker et~al.(2020)Duecker, Bauschmann, Hansen, Kreuzer, and
  Seifried]{duecker2020hydrobatics}
Daniel~A. Duecker, Nathalie Bauschmann, Tim Hansen, Edwin Kreuzer, and Robert
  Seifried.
\newblock Towards micro robot hydrobatics: Vision-based guidance, navigation,
  and control for agile underwater vehicles in confined environments.
\newblock In \emph{2020 IEEE/RSJ International Conference on Intelligent Robots
  and Systems (IROS)}, pages 1819--1826, 2020.
\newblock \doi{10.1109/IROS45743.2020.9341051}.

\bibitem[Geneva et~al.(2020)Geneva, Eckenhoff, Lee, Yang, and
  Huang]{geneva2020openvins}
Patrick Geneva, Kevin Eckenhoff, Woosik Lee, Yulin Yang, and Guoquan Huang.
\newblock {OpenVINS}: A research platform for visual-inertial estimation.
\newblock In \emph{2020 IEEE International Conference on Robotics and
  Automation (ICRA)}, pages 4666--4672, 2020.
\newblock \doi{10.1109/ICRA40945.2020.9196524}.

\bibitem[Hartley and Zisserman(2004)]{hartley2004multiple}
Richard Hartley and Andrew Zisserman.
\newblock \emph{Multiple View Geometry in Computer Vision}.
\newblock Cambridge University Press, 2nd edition, 2004.

\bibitem[Heffner et~al.(2025)Heffner, Walter, Scheider, and
  Sternberg]{heffner2025uli}
Ellen Heffner, Annika~L. Walter, Annette Scheider, and Harald Sternberg.
\newblock Laboratory-based assessment of the underwater laser scanner {ULi}.
\newblock \emph{The International Archives of the Photogrammetry, Remote
  Sensing and Spatial Information Sciences}, XLVIII-2/W10-2025:\penalty0
  123--129, 2025.
\newblock \doi{10.5194/isprs-archives-XLVIII-2-W10-2025-123-2025}.

\bibitem[Jocher and Qiu(2024)]{jocher2024yolo11}
Glenn Jocher and Jing Qiu.
\newblock Ultralytics {YOLO11}.
\newblock Software, 2024.
\newblock URL \url{https://docs.ultralytics.com/models/yolo11/}.

\bibitem[Li et~al.(2020)Li, Wang, and Ramanan]{li2020streaming}
Mengtian Li, Yu-Xiong Wang, and Deva Ramanan.
\newblock Towards streaming perception.
\newblock In \emph{Computer Vision -- ECCV 2020}, pages 473--488, 2020.
\newblock \doi{10.1007/978-3-030-58536-5_28}.

\bibitem[Liu et~al.(2019)Liu, Liu, Duan, and Tan]{liu2019circle}
Zhenyu Liu, Xia Liu, Guifang Duan, and Jianrong Tan.
\newblock Precise pose and radius estimation of circular target based on
  binocular vision.
\newblock \emph{Measurement Science and Technology}, 30\penalty0 (2):\penalty0
  025006, 2019.
\newblock \doi{10.1088/1361-6501/aaf8c8}.

\bibitem[Lloret et~al.(2012)Lloret, Sendra, Ardid, and
  Rodrigues]{lloret2012underwater}
Jaime Lloret, Sandra Sendra, Miguel Ardid, and Joel J. P.~C. Rodrigues.
\newblock Underwater wireless sensor communications in the 2.4 {GHz} {ISM}
  frequency band.
\newblock \emph{Sensors}, 12\penalty0 (4):\penalty0 4237--4264, 2012.
\newblock \doi{10.3390/s120404237}.

\bibitem[Loshchilov and Hutter(2019)]{loshchilov2019adamw}
Ilya Loshchilov and Frank Hutter.
\newblock Decoupled weight decay regularization.
\newblock In \emph{International Conference on Learning Representations
  (ICLR)}, 2019.

\bibitem[Lowe(1991)]{lowe1991fitting}
David~G. Lowe.
\newblock Fitting parameterized three-dimensional models to images.
\newblock \emph{IEEE Transactions on Pattern Analysis and Machine
  Intelligence}, 13\penalty0 (5):\penalty0 441--450, 1991.

\bibitem[Lupashin et~al.(2014)Lupashin, Hehn, Mueller, Schoellig, Sherback, and
  D'Andrea]{lupashin2014arena}
Sergei Lupashin, Markus Hehn, Mark~W. Mueller, Angela~P. Schoellig, Michael
  Sherback, and Raffaello D'Andrea.
\newblock A platform for aerial robotics research and demonstration: The
  {Flying Machine Arena}.
\newblock \emph{Mechatronics}, 24:\penalty0 41--54, 2014.
\newblock \doi{10.1016/j.mechatronics.2013.11.006}.

\bibitem[Lynen et~al.(2015)Lynen, Sattler, Bosse, Hesch, Pollefeys, and
  Siegwart]{lynen2015localization}
Simon Lynen, Torsten Sattler, Michael Bosse, Joel Hesch, Marc Pollefeys, and
  Roland Siegwart.
\newblock Get out of my lab: Large-scale, real-time visual-inertial
  localization.
\newblock In \emph{Proceedings of Robotics: Science and Systems}, 2015.

\bibitem[Manderson et~al.(2020)Manderson, {Gamboa Higuera}, Wapnick, Tremblay,
  Shkurti, Meger, and Dudek]{manderson2020nav2goal}
Travis Manderson, Juan~Camilo {Gamboa Higuera}, Stefan Wapnick,
  Jean-Fran\c{c}ois Tremblay, Florian Shkurti, David Meger, and Gregory Dudek.
\newblock Vision-based goal-conditioned policies for underwater navigation in
  the presence of obstacles.
\newblock In \emph{Proceedings of Robotics: Science and Systems}, 2020.

\bibitem[Olson(2011)]{olson2011tags}
Edwin Olson.
\newblock {AprilTag}: A robust and flexible visual fiducial system.
\newblock In \emph{IEEE International Conference on Robotics and Automation},
  pages 3400--3407, 2011.

\bibitem[Palomeras et~al.(2016)Palomeras, Pe{\~n}alver, Massot-Campos, Negre,
  Fern{\'a}ndez, Ridao, Sanz, and Oliver-Codina]{palomeras2016intervention}
Narc{\'i}s Palomeras, Antonio Pe{\~n}alver, Miquel Massot-Campos, Pep~Llu{\'i}s
  Negre, Jos{\'e}~Javier Fern{\'a}ndez, Pere Ridao, Pedro~J. Sanz, and Gabriel
  Oliver-Codina.
\newblock {I-AUV} docking and panel intervention at sea.
\newblock \emph{Sensors}, 16\penalty0 (10):\penalty0 1673, 2016.

\bibitem[Qin et~al.(2019)Qin, Cao, Pan, Li, and Shen]{qin2019vinsfusion}
Tong Qin, Shaozu Cao, Jie Pan, Peiliang Li, and Shaojie Shen.
\newblock {VINS-Fusion}: An optimization-based multi-sensor state estimator.
\newblock Software, revision
  \href{https://github.com/HKUST-Aerial-Robotics/VINS-Fusion/tree/be55a937a57436548ddfb1bd324bc1e9a9e828e0}{be55a93},
  2019.
\newblock URL \url{https://github.com/HKUST-Aerial-Robotics/VINS-Fusion}.

\bibitem[Rahman et~al.(2022)Rahman, {Quattrini Li}, and
  Rekleitis]{rahman2022svin2}
Sharmin Rahman, Alberto {Quattrini Li}, and Ioannis Rekleitis.
\newblock {SVIn2}: A multi-sensor fusion-based underwater {SLAM} system.
\newblock \emph{The International Journal of Robotics Research}, 41\penalty0
  (11--12):\penalty0 1022--1042, 2022.

\bibitem[Rublee et~al.(2011)Rublee, Rabaud, Konolige, and
  Bradski]{rublee2011orb}
Ethan Rublee, Vincent Rabaud, Kurt Konolige, and Gary Bradski.
\newblock {ORB}: An efficient alternative to {SIFT} or {SURF}.
\newblock In \emph{IEEE International Conference on Computer Vision}, pages
  2564--2571, 2011.

\bibitem[Safaee-Rad et~al.(1992)Safaee-Rad, Tchoukanov, Smith, and
  Benhabib]{safaeerad1992circular}
Reza Safaee-Rad, Ivo Tchoukanov, Kenneth~Carless Smith, and Bensiyon Benhabib.
\newblock Three-dimensional location estimation of circular features for
  machine vision.
\newblock \emph{IEEE Transactions on Robotics and Automation}, 8\penalty0
  (5):\penalty0 624--640, 1992.

\bibitem[Shen et~al.(2026)Shen, Hong, Zeng, Zhang, Chui, Hong, and
  Wu]{shen2026gevi}
Yuan Shen, Yuze Hong, Guangyang Zeng, Tengfei Zhang, Pui~Yi Chui, Ziyang Hong,
  and Junfeng Wu.
\newblock {GeVI-SLAM}: Gravity-enhanced stereo visual--inertial {SLAM} for
  underwater robots.
\newblock In \emph{2026 IEEE International Conference on Robotics and
  Automation (ICRA)}, pages 18275--18282, 2026.
\newblock \doi{10.1109/ICRA57385.2026.11696828}.

\bibitem[Singh et~al.(2024)Singh, Hong, Rypkema, and
  Leonard]{singh2024optiacoustic}
Kurran Singh, Jungseok Hong, Nicholas~R. Rypkema, and John~J. Leonard.
\newblock Opti-acoustic semantic {SLAM} with unknown objects in underwater
  environments.
\newblock In \emph{2024 IEEE/RSJ International Conference on Intelligent Robots
  and Systems (IROS)}, pages 1169--1176, 2024.
\newblock \doi{10.1109/IROS58592.2024.10802819}.

\bibitem[Soheilian and Br{\'e}dif(2014)]{soheilian2014circle}
B.~Soheilian and M.~Br{\'e}dif.
\newblock Multi-view {3D} circular target reconstruction with uncertainty
  analysis.
\newblock \emph{ISPRS Annals of the Photogrammetry, Remote Sensing and Spatial
  Information Sciences}, II-3:\penalty0 143--148, 2014.

\bibitem[Sol{\`a}(2017)]{sola2017eskf}
Joan Sol{\`a}.
\newblock Quaternion kinematics for the error-state {Kalman} filter.
\newblock arXiv:1711.02508, 2017.

\bibitem[Sweeney et~al.(2015)Sweeney, Flynn, Nuernberger, Turk, and
  H{\"o}llerer]{sweeney2015gravity}
Chris Sweeney, John Flynn, Benjamin Nuernberger, Matthew Turk, and Tobias
  H{\"o}llerer.
\newblock Efficient computation of absolute pose for gravity-aware augmented
  reality.
\newblock In \emph{IEEE International Symposium on Mixed and Augmented
  Reality}, pages 19--24, 2015.

\bibitem[Treibitz et~al.(2012)Treibitz, Schechner, Kunz, and
  Singh]{treibitz2012flat}
T.~Treibitz, Y.~Schechner, C.~Kunz, and H.~Singh.
\newblock Flat refractive geometry.
\newblock \emph{IEEE Transactions on Pattern Analysis and Machine
  Intelligence}, 34\penalty0 (1):\penalty0 51--65, 2012.
\newblock \doi{10.1109/TPAMI.2011.105}.

\bibitem[van Hasselt et~al.(2016)van Hasselt, Guez, and
  Silver]{vanhasselt2016double}
Hado van Hasselt, Arthur Guez, and David Silver.
\newblock Deep reinforcement learning with double {Q}-learning.
\newblock \emph{Proceedings of the AAAI Conference on Artificial Intelligence},
  30\penalty0 (1), 2016.
\newblock \doi{10.1609/aaai.v30i1.10295}.

\bibitem[Xiang et~al.(2015)Xiang, Alahi, and Savarese]{xiang2015track}
Yu~Xiang, Alexandre Alahi, and Silvio Savarese.
\newblock Learning to track: Online multi-object tracking by decision making.
\newblock In \emph{2015 IEEE International Conference on Computer Vision
  (ICCV)}, pages 4705--4713, 2015.
\newblock \doi{10.1109/ICCV.2015.534}.

\bibitem[Xu et~al.(2024)Xu, Jiang, Li, Wang, Xie, Li, Qi, Li, and
  Cao]{xu2024stereo}
Shuo Xu, Yanqing Jiang, Ye~Li, Bo~Wang, Tianqi Xie, Shuchang Li, Haodong Qi,
  Ao~Li, and Jian Cao.
\newblock A stereo visual navigation method for docking autonomous underwater
  vehicles.
\newblock \emph{Journal of Field Robotics}, 41\penalty0 (2):\penalty0 374--395,
  2024.

\bibitem[Xu et~al.(2022)Xu, Cai, He, Lin, and Zhang]{xu2022fastlio}
Wei Xu, Yixi Cai, Dongjiao He, Jiarong Lin, and Fu~Zhang.
\newblock {FAST-LIO2}: Fast direct {LiDAR}-inertial odometry.
\newblock \emph{IEEE Transactions on Robotics}, 38\penalty0 (4):\penalty0
  2053--2073, 2022.
\newblock \doi{10.1109/TRO.2022.3141876}.

\bibitem[Yang et~al.(2023)Yang, Geneva, Zuo, and Huang]{yang2023selfcal}
Yulin Yang, Patrick Geneva, Xingxing Zuo, and Guoquan Huang.
\newblock Online self-calibration for visual-inertial navigation: Models,
  analysis, and degeneracy.
\newblock \emph{IEEE Transactions on Robotics}, 39\penalty0 (5):\penalty0
  3479--3498, 2023.
\newblock \doi{10.1109/TRO.2023.3275878}.

\bibitem[Zhang(1997)]{zhang1997estimation}
Zhengyou Zhang.
\newblock Parameter estimation techniques: A tutorial with application to conic
  fitting.
\newblock \emph{Image and Vision Computing}, 15\penalty0 (1):\penalty0 59--76,
  1997.

\end{thebibliography}
